\documentclass{article}
\usepackage{iclr2027_conference,times}
\usepackage[T1]{fontenc}
\usepackage[utf8]{inputenc}
\usepackage{graphicx,booktabs,amsmath,amssymb,array,multirow,xcolor}
\usepackage{microtype}
\usepackage{float}
\usepackage{hyperref}
\usepackage{url}
\usepackage{placeins}
\usepackage{corel_arxiv}
\hypersetup{colorlinks=true,citecolor=blue,linkcolor=blue,urlcolor=blue,
  pdftitle={Infographics as a Visual Language: Learning through Context and Reconstruction},
  pdfauthor={Jinrui Yang, Xueqing Deng, Yuanze Lin, Zhuohao Li, Steve Yves, Cihang Xie, Yuyin Zhou, Yu Tian}}
\graphicspath{{paper_images/}}
\newcommand{\corel}{CoReL}

\newcommand{\nr}{\mathrm{reason}}
\newcommand{\render}{\mathrm{render}}
\newcommand{\cs}{\mathrm{synth}}

\title{Infographics as a Visual Language:\\Learning through Context and Reconstruction}
\author{%
  Jinrui Yang\textsuperscript{1,3}\quad Xueqing Deng\textsuperscript{3}\quad
  Yuanze Lin\textsuperscript{2}\quad Zhuohao Li\textsuperscript{3}\\[2pt]
  Steve Yves\textsuperscript{3}\quad Cihang Xie\textsuperscript{1}\quad
  Yuyin Zhou\textsuperscript{1}\quad Yu Tian\textsuperscript{3}\\[6pt]
  {\fontsize{9.5}{12}\selectfont
  \textsuperscript{1}University of California, Santa Cruz\quad
  \textsuperscript{2}University of Oxford\quad
  \textsuperscript{3}Tencent Hunyuan, US}%
}
\newcommand{\projecturl}{https://rayjryang.github.io/CoReL-Page/}
\begin{document}
\corelfrontpage
\noindent\begin{minipage}{\linewidth}
\maketitle
\begingroup
\setlength{\intextsep}{5pt}
\begin{figure}[H]
  \centering
  \includegraphics[pagebox=cropbox,width=0.80\linewidth]{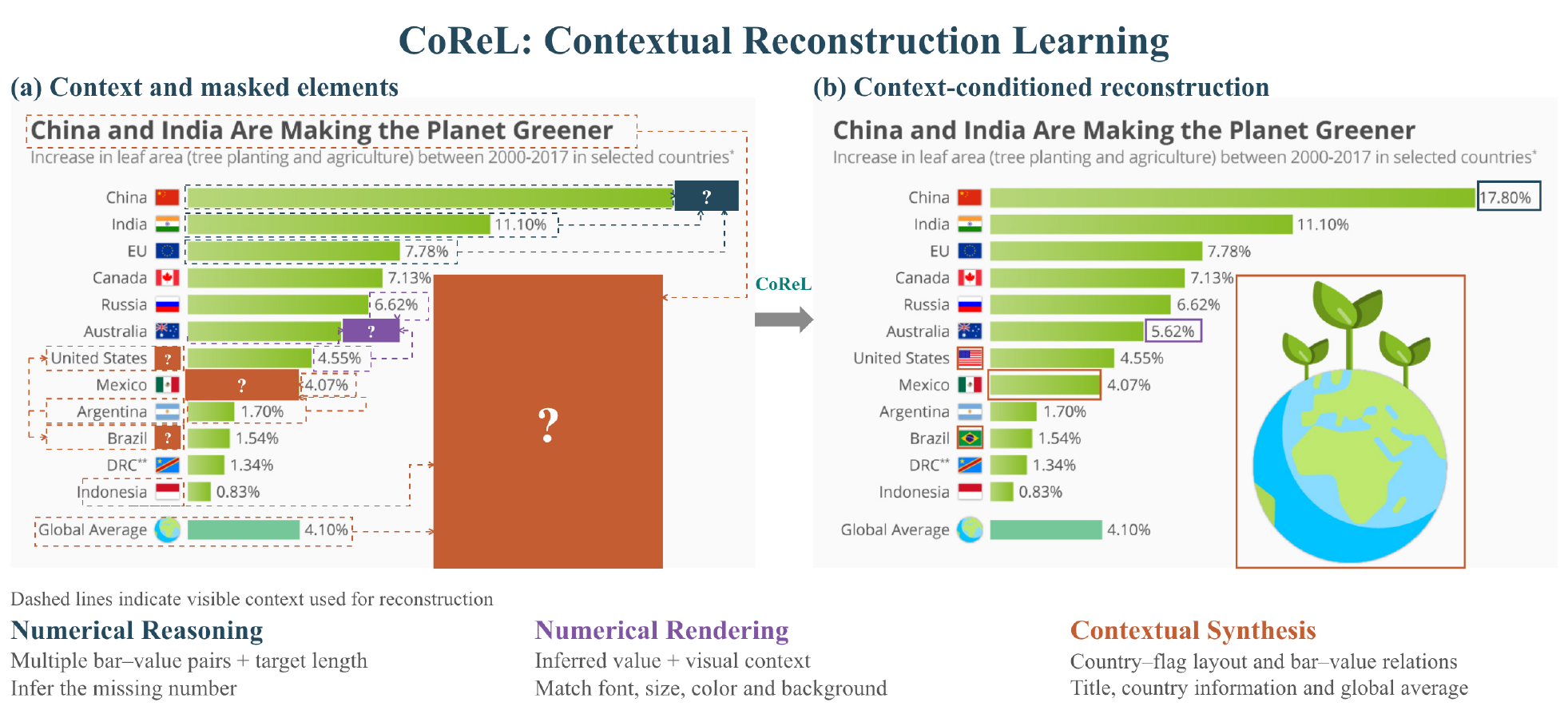}
  \vspace{-5pt}
  \small\caption{Learning infographic visual language through contextual reconstruction.
  \corel{} uses infographic elements as complementary prediction targets:
  Numerical Reasoning recovers numerical text; Numerical Rendering expresses
  the inferred content within the image; Contextual Synthesis completes graphical elements.
  The surrounding infographic supplies context for all three.}
  \label{fig:teaser}
\end{figure}
\endgroup
\begin{abstract}
Advances in multimodal models have improved chart understanding and image generation, yet it remains unclear how well these models capture the relationships that make an infographic meaningful. Infographics communicate through a visual language in which numerical values, text, and graphical elements complement and constrain one another. We introduce \textbf{CoReL (Contextual Reconstruction Learning)}, a data construction and pretraining recipe for learning infographic visual language through contextual reconstruction. CoReL organizes learning around three complementary tasks---\textbf{Numerical Reasoning}, \textbf{Numerical Rendering}, and \textbf{Contextual Synthesis}---that connect numerical meaning, visual expression, and contextual compatibility. We build \textbf{InfoContext}, a training corpus of 1.7M images containing 49M annotated regions, including 27M numerical-text bounding boxes and 22M graphical bounding boxes. We also introduce \textbf{InfoContext-Bench}, a human-annotated benchmark spanning the three tasks. Both resources will be made publicly available. We apply CoReL to an existing unified understanding-and-generation model through element-masked reconstruction and evaluate its performance across the three tasks. This objective requires the model to comprehensively capture the visual context, particularly the relationships among the visible visual components, the text, and the masked region. Experiments reveal substantial limitations in existing public models, whereas our model consistently achieves stronger performance across all three tasks. Beyond element reconstruction, numerical-reasoning pretraining with CoReL further improves downstream chart question answering on both BAGEL and Qwen, with consistent gains across benchmarks. These results establish contextual reconstruction as an effective framework for learning infographic visual language, with benefits extending from element completion to reasoning across chart elements.
\end{abstract}

\end{minipage}
\restoregeometry
\flushbottom
\section{Introduction}
\label{sec:intro}
Infographics communicate through relationships among numerical values, text, and graphical elements. A bar expresses a quantity relative to a scale, its label names that quantity, and an icon connects it to a category or topic. Together, these elements form an \emph{infographic visual language}: understanding an element requires interpreting its context, while generating it requires preserving the relationships that give it meaning.

Existing chart question answering (QA) and image generation provide incomplete supervision for these relationships. Whole-image questions need not require connecting a value to its visual encoding. For example, \citet{encqa} report that 81\% of the human-labeled ChartQA test questions can be answered from textual annotations alone. InfoChartQA further shows that infographic-specific presentation challenges current vision-language models (VLMs) \citep{infochartqa}. On the generation side, producing a plausible-looking chart does not ensure numerical correctness or preservation of surrounding information \citep{igenbench,charte3}. These observations motivate learning these relationships through individual infographic elements and their context.

We propose \textbf{CoReL} (Contextual Reconstruction Learning), which explicitly models these relationships by masking elements and reconstructing them from the remaining context (Figure~\ref{fig:teaser}). Removing a bar's numerical label creates an inference problem grounded in other value--mark pairs. Drawing the label also requires expressing the inferred value in a compatible visual form. Removing a graphical element reverses the direction: the model must recover geometry or pictorial content from numerical and semantic context. These complementary prediction directions define \textbf{Numerical Reasoning}, \textbf{Numerical Rendering}, and \textbf{Contextual Synthesis}. The original elements serve as targets, yielding many reconstruction examples per image without separately authored QA pairs.

The modeling contribution is formulating infographic learning as conditional reconstruction across text and image outputs. We instantiate it in BAGEL \citep{bagel}, an existing unified understanding-and-generation model, using its native objectives.
Scaling contextual reconstruction requires infographics whose chart elements (e.g., numerical labels, quantitative marks, and human-recognizable objects (HROs)) provide mutual context, with annotations localizing elements for masking and reconstruction. InfoDet~\citep{infodet} provides rich element annotations for approximately 100K infographics, while ChartGalaxy~\citep{chartgalaxy} offers a million-scale collection of diverse infographic designs. To enable contextual reconstruction on this larger collection, we introduce \textbf{InfoContext}, which augments ChartGalaxy’s synthetic infographics with fine-grained annotations of numerical text and graphical elements. With 1.7M images and 49M annotated regions, including 27M numerical-text and 22M graphical bounding boxes, InfoContext supplies localized supervision for both textual and visual reconstruction, enabling CoReL to learn diverse element--context relationships. To evaluate recovery of these relationships under missing information, we introduce \textbf{InfoContext-Bench}, which tests numerical and graphical reconstruction under controlled removal of infographic elements.

Experiments establish two complementary benefits. On reconstruction, CoReL outperforms the evaluated open models across the three tasks, with a growing numerical-reasoning advantage as more context is removed. Supplying correct numbers or descriptions of missing objects helps image-editing baselines, yet substantial gaps remain. On downstream chart understanding, Numerical Reasoning pretraining consistently improves both BAGEL and Qwen3.5-4B~\citep{qwen35four} across two public benchmarks: in-domain ChartGalaxy QA~\citep{chartgalaxy} and out-of-domain, unseen-task EncQA~\citep{encqa}. These gains across models and domains connect element reconstruction to broader reasoning over chart elements.

Our contributions are: (1) a modeling formulation that learns numerical, visual, and semantic relationships through three complementary reconstruction tasks; (2) InfoContext, a 1.7M-image corpus with 49M element-level annotations enabling contextual reconstruction learning at scale, and InfoContext-Bench, a human-annotated benchmark assessing numerical inference and context-consistent visual reconstruction; and (3) substantial improvements in numerical reasoning and visual reconstruction, with downstream chart-QA gains across two model families and an out-of-domain benchmark, demonstrating transferable chart understanding through reconstruction-based learning.

\section{Related Work}
\label{sec:related}
\paragraph{\mdseries \textbf{Chart and infographic understanding.}}
ChartQA studies visual and logical reasoning over charts \citep{chartqa}. ChartGalaxy expands infographic design diversity and data scale \citep{chartgalaxy}; InfoDet provides annotations of quantitative marks and human-recognizable objects (HROs) \citep{infodet}. EncQA targets reasoning over visual encodings, while InfoChartQA examines infographic-specific difficulties \citep{encqa,infochartqa}. These resources motivate interpreting element relationships beyond reading text. InfoContext supplies such reconstruction supervision; InfoContext-Bench measures recovery of withheld content.

\paragraph{\mdseries \textbf{Reconstruction and visual-language pretraining.}}
Masked reconstruction learns representations from existing data \citep{mae}. Pix2Struct uses screenshot parsing, MatCha combines chart derendering and mathematical reasoning, ChartT5 predicts masked table content, and UniChart combines extraction with chart reasoning \citep{pix2struct,matcha,chartt5,unichart}. DePlot translates charts into tables for subsequent language-model reasoning, and NOPD learns from clean and corrupted images through self-distillation \citep{deplot,nopd}. Beyond charts, combining glyph-level visual information with textual context has improved semantic representations for natural language inference \citep{jin-ataman-2022-logographic}. CoReL uses reconstruction for infographic elements: a numerical region supports textual inference and visual realization, while graphical reconstruction learns dependence on numerical and semantic context. The formulation spans understanding and generation.

\paragraph{\mdseries \textbf{Unified models and information-preserving generation.}}
BAGEL unifies text prediction and image generation through multimodal pretraining \citep{bagel}. Recent editors, including Qwen-Image-Edit-2511, FireRed-Image-Edit-1.1, and LongCat-Image-Edit, support instruction-based image manipulation \citep{qwenedit,firered,longcat}. IGenBench and ChartE$^3$ assess information reliability in infographic generation and chart editing \citep{igenbench,charte3}. Our setting requires inferring content unspecified by instructions, unlike assisted settings supplying values or target descriptions; we assess correctness and preservation.

\section{Contextual Reconstruction Learning}
\label{sec:method}
CoReL unifies three complementary tasks: Numerical Reasoning predicts text tokens, while Numerical Rendering and Contextual Synthesis generate images.

\begin{figure}[t]
  \centering
  \includegraphics[pagebox=cropbox,width=\linewidth]{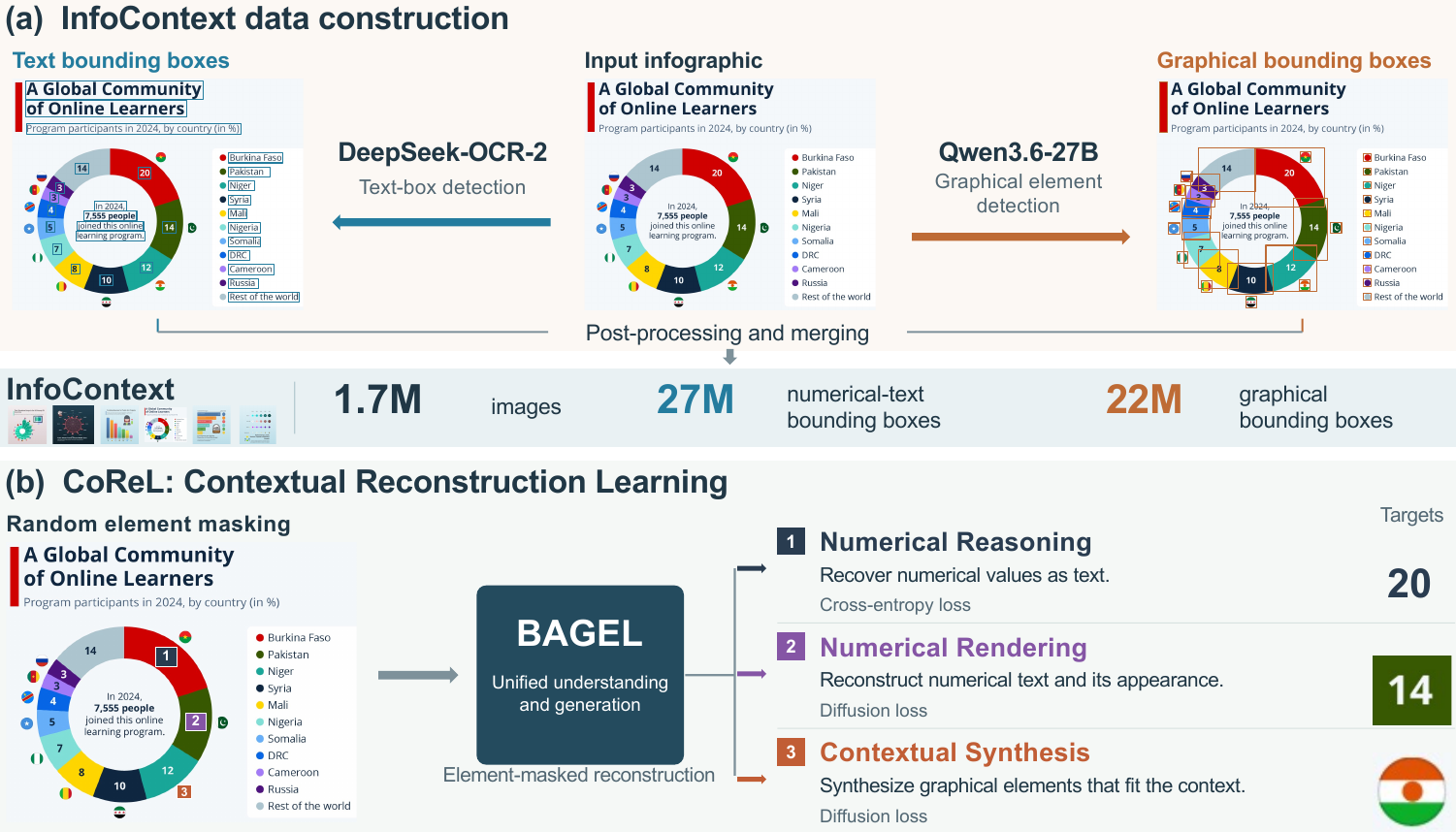}
  \vspace{-25pt}
  \caption{CoReL: data construction and contextual reconstruction. Numerical-text and graphical regions turn existing infographics into reconstruction examples. Randomly masking these elements yields text targets for Numerical Reasoning and image targets for Numerical Rendering and Contextual Synthesis. The three tasks share BAGEL's existing backbone.}
  \label{fig:framework}
\end{figure}

\paragraph{\mdseries \textbf{Elements as conditional prediction targets.}}
Let $I$ be an infographic with $N$ elements $\mathcal E=\{(b_i,k_i,y_i)\}_{i=1}^{N}$, where $b_i$ is a bounding box, $k_i$ is its type, and $y_i$ is its numerical transcription when applicable. For task $t\in\{\mathrm{reason},\mathrm{render},\mathrm{synth}\}$, let $\mathcal M_t\subseteq\{1,\ldots,N\}$ index the masked elements. The masked image is $\widetilde I_t=\operatorname{Mask}(I,\{b_i:i\in\mathcal M_t\})$. The two numerical tasks select numerical-text elements, whereas Contextual Synthesis selects graphical elements. The input is the masked image, with solid boxes marking target locations, plus a task instruction and textual context. The reconstruction target is the masked content. This supervises an element’s dependence on surrounding evidence rather than a global image description. Masking multiple elements further reduces available context. The shared model $f_\theta^t$ uses parameters $\theta$ for task $t$; instructions are implicit.
\paragraph{\mdseries \textbf{Numerical Reasoning.}}
The model predicts masked numerical values as text:
\begin{equation}
 \widehat{\mathbf y}=(\hat y_i)_{i\in\mathcal M_{\nr}}
 =f_\theta^{\nr}(\widetilde I_{\nr}),
\end{equation}
where $\widehat{\mathbf y}$ lists predicted numerical transcriptions in reading order, and $\hat y_i$ denotes masked element $i$'s predicted text. For example, comparing a bar's extent with visible bars and their values can reveal its masked label. Textual sequences or aggregate constraints can also reveal some targets. Benchmark difficulty levels distinguish these cases rather than assuming uniform evidence requirements.

\paragraph{\mdseries \textbf{Numerical Rendering.}}
Masking the same elements, this task generates a completed image:
\begin{equation}
 \widehat I_{\render}=f_\theta^{\render}(\widetilde I_{\render},a),
\end{equation}
where $\widehat I_{\render}$ is the generated image and $a$ is auxiliary textual input, such as the chart title. In the primary \emph{context-only} condition, $a$ does not disclose the target values: the model must infer them and render readable labels with appropriate placement and style. A diagnostic \emph{value-conditioned} evaluation supplies the correct values in $a$, reducing inference requirements while still requiring accurate rendering and chart preservation.

\paragraph{\mdseries \textbf{Contextual Synthesis.}}
The model reconstructs masked graphical elements in an image:
\begin{equation}
 \widehat I_{\cs}=f_\theta^{\cs}(\widetilde I_{\cs},c),
\end{equation}
where $\widehat I_{\cs}$ is the generated image and $c$ is available textual context. Targets include chart elements, such as bars and pie sectors, and HROs, such as icons and illustrations. A reconstructed bar should agree with its value and surrounding scale; a reconstructed HRO should fit the infographic's topic and composition. The primary evaluation supplies the existing chart title for topical context without explicitly describing the masked object.

\paragraph{\mdseries \textbf{One backbone, complementary objectives.}}
We instantiate CoReL in BAGEL~\citep{bagel} without additional modules, sampling tasks at 1:1:1. The objective is:
\begin{equation}
 \mathcal L=
 \underbrace{\lambda_{\mathrm{CE}}\mathcal L_{\mathrm{CE}}^{\nr}}_{\text{Numerical Reasoning}}
 +\underbrace{\lambda_{\mathrm{FM}}\mathcal L_{\mathrm{FM}}^{\render}}_{\text{Numerical Rendering}}
 +\underbrace{\lambda_{\mathrm{FM}}\mathcal L_{\mathrm{FM}}^{\cs}}_{\text{Contextual Synthesis}}.
 \label{eq:training}
\end{equation}
Here $\mathcal L_{\mathrm{CE}}$ denotes cross-entropy on numerical text tokens, and $\mathcal L_{\mathrm{FM}}$ denotes flow-matching reconstruction loss on VAE image latents~\citep{bagel,flowmatching}; superscripts identify task contributions. We use $\lambda_{\mathrm{CE}}=0.25$ and $\lambda_{\mathrm{FM}}=1$. Numerical Reasoning thus contributes the text-token loss, while Numerical Rendering and Contextual Synthesis contribute the two image reconstruction terms. Original pixels and numerical transcriptions supply supervision. Numerical targets encourage precise value recovery; image targets require visual expression or context-compatible graphical completion. Appendix~\ref{app:implementation} specifies masking and optimization.

\section{InfoContext and InfoContext-Bench}
\label{sec:data}
\subsection{InfoContext: scalable element-level supervision}

We construct InfoContext from ChartGalaxy's synthetic infographics \citep{chartgalaxy}, with InfoDet's element vocabulary \citep{infodet} and annotations for graphical reconstruction. DeepSeek-OCR-2~\citep{deepseekocr2} extracts text regions and transcriptions, and Qwen3.6-27B~\citep{qwen36} detects graphical components. Filtering and merging detections yield 1.7M images with 27M numerical-text boxes and 22M graphical boxes (Figure~\ref{fig:framework}). These count source images and regions, not separately authored questions. Target sampling yields multiple reconstruction examples per image. Numerical annotations support both numerical tasks; graphical annotations support Contextual Synthesis.

The training data are synthetic; real ChartGalaxy images are reserved for evaluation. All benchmark images are excluded from training. Synthetic numerical benchmark images come from ChartGalaxy's official QA evaluation split. Before graphical test sampling, DINOv2 feature clustering reduces redundancy \citep{dinov2}. Construction and separation details are in Appendix~\ref{app:implementation}.

\subsection{InfoContext-Bench: recovery from incomplete context}
InfoContext-Bench evaluates recovery of missing numerical and graphical content from visible infographic context. Numerical Reasoning tests inference from textual evidence and quantitative visual encodings. Numerical Rendering tests in-place label restoration while preserving surrounding content, as when repairing incomplete charts. Contextual Synthesis assesses graphical completion under numerical and semantic constraints, such as recovering an occluded bar or a missing HRO.

\begin{figure}[t]
\vspace{-20pt}
  \centering
    \includegraphics[pagebox=cropbox,width=\linewidth]{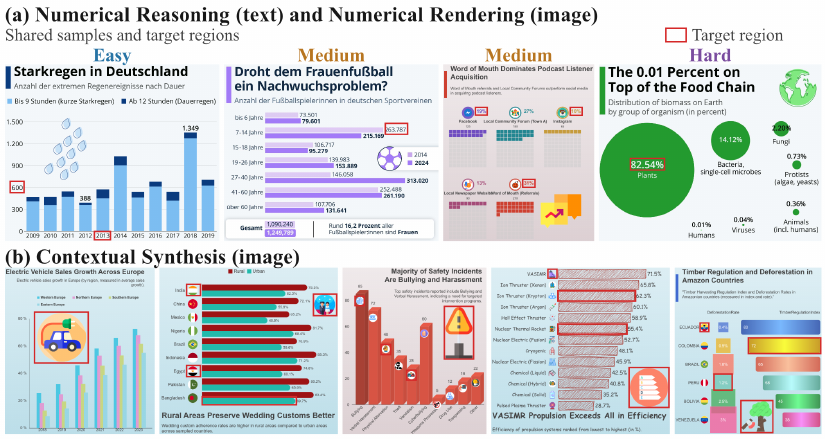}
  \vspace{-20pt}\caption{InfoContext-Bench. Numerical Reasoning and Numerical Rendering share numerical targets at three difficulty levels: Easy, Medium, and Hard. Their outputs differ: text versus a completed image. Contextual Synthesis covers Structural Targets (chart elements) and Semantic Targets (human-recognizable objects; HROs). Red outlines mark targets in reference examples.}
  
  \label{fig:benchmark}
\end{figure}
\paragraph{\mdseries  \textbf{Numerical targets.}}
The two numerical tasks share 5,353 manually annotated numerical-text boxes across 1,157 images (378 synthetic and 779 real; Table~\ref{tab:benchmark_counts}). These shared targets match content across text and image outputs. We define three difficulty levels. Easy relies on local textual regularities; Medium uses relationships among numerical and graphical elements; and Hard requires these relationships with spatially sparser or more distant evidence. Numerical Reasoning uses single and multiple masks; Numerical Rendering uses context-only and value-conditioned inputs.
\begin{table}[t]
\vspace{-15pt}
\centering
\caption{Shared numerical targets: 1,157 images and 5,353 annotated boxes for both tasks.}
\label{tab:benchmark_counts}
{\small
\setlength{\tabcolsep}{4pt}
\begin{tabular}{@{}lrrrrr@{}}
\toprule
Source & Images & Easy boxes & Medium boxes & Hard boxes & Total boxes \\
\midrule
Synthetic & 378 & 792 & 1,216 & 24 & 2,032 \\
Real & 779 & 1,000 & 2,000 & 321 & 3,321 \\
\midrule
Total & 1,157 & 1,792 & 3,216 & 345 & 5,353 \\
\bottomrule
\end{tabular}
}
\end{table}

\paragraph{\mdseries \textbf{Graphical targets.}}
Contextual Synthesis uses InfoDet’s human annotations~\citep{infodet} to evaluate two graphical target categories: \textbf{Structural Targets}, covering chart elements, and \textbf{Semantic Targets}, covering human-recognizable objects (HROs). This separates reconstruction of low-level quantitative structures from completion of high-level semantic entities. The Structural evaluation comprises 200 targets (50 each for \textbf{bars}, \textbf{areas under lines}, \textbf{lines}, and \textbf{stacked bars}), while the Semantic evaluation contains 219 images with one recognizable object per image. All primary comparisons use the masked image and its own title.

\section{Experiments}
\label{sec:experiments}
We evaluate reconstruction, the effect of joint training on each task (Appendix~\ref{app:joint_training}), and transfer to chart QA. We train BAGEL jointly on all three tasks for 60k steps. We compare CoReL with released general-purpose VLMs and chart/document models for Numerical Reasoning and with Qwen-Image-Edit-2511, FireRed-Image-Edit-1.1, and LongCat-Image-Edit for image reconstruction. GPT-5.5-Pro serves as a separate commercial reference~\citep{gpt55}. Appendix~\ref{app:models} lists model versions and references.

\paragraph{\mdseries \textbf{Image reconstruction metrics.}}
Both image reconstruction tasks use complementary visual fidelity measures. MAE and PSNR quantify pixel fidelity, while SSIM measures local structural similarity~\citep{ssim}. LPIPS and DISTS assess perceptual differences~\citep{lpips,dists}, and CLIP-I and DINO measure similarity between generated and reference image embeddings~\citep{clip,dinov2}. These measures assess reconstruction beyond pixel agreement. Implementation details are in Appendix~\ref{app:visual_metrics}.

\subsection{Numerical Reasoning}
For target $i$, we parse predicted and reference texts $\hat y_i,y_i$ into values $\hat v_i,v_i$ and compute
\begin{equation}
 s(\hat v_i,v_i)=100\max\!\left(0,1-\frac{|\hat v_i-v_i|}{|v_i|+\epsilon}\right),
 \qquad \epsilon=10^{-8}.
 \label{eq:score}
\end{equation}
Micro averages the score over target boxes. Missing or invalid predictions score zero. \emph{All-correct accuracy} requires exact numerical recovery of every target in an input. Appendix~\ref{app:metrics} defines parsing and aggregation.
\begin{table}[t]
\vspace{-30pt}
\centering
\caption{Numerical Reasoning. Micro and difficulty scores ($\uparrow$). Multi-mask columns give the maximum targets masked per image. GPT-5.5-Pro is a separate commercial reference.}
\label{tab:reasoning_main}
{\footnotesize
\setlength{\tabcolsep}{3pt}
\begin{tabular}{@{}lrrrrrrrr@{}}
\toprule
Model & \multicolumn{4}{c}{Single mask} & \multicolumn{4}{c}{Multi-mask Micro} \\
\cmidrule(lr){2-5}\cmidrule(l){6-9}
 & Micro & Easy & Medium & Hard & 2 & 3 & 4 & 5 \\
\midrule
\multicolumn{9}{l}{\itshape Commercial reference} \\
GPT-5.5-Pro & 97.03 & 98.33 & 97.30 & 87.55 & 95.95 & 95.21 & 94.42 & 94.29 \\
\midrule
\multicolumn{9}{l}{\itshape Chart/document baselines} \\
CLI-7B & 45.00 & 30.58 & 54.52 & 31.13 & 44.29 & 42.52 & 40.94 & 39.65 \\
Granite-4.0-3B-Vision & 46.48 & 31.17 & 56.36 & 33.79 & 44.44 & 43.14 & 40.92 & 39.24 \\
\midrule
\multicolumn{9}{l}{\itshape General-purpose VLMs} \\
LLaVA-OneVision-2-8B & 45.74 & 29.23 & 56.17 & 34.32 & 45.67 & 43.29 & 41.46 & 40.16 \\
Kimi-VL-A3B-2506 & 46.46 & 31.44 & 56.47 & 31.20 & 39.05 & 32.48 & 26.71 & 24.19 \\
Qwen2.5-VL-7B & 46.85 & 30.72 & 56.69 & 38.97 & 48.24 & 44.84 & 42.73 & 41.22 \\
MiniCPM-V-4.5 & 48.12 & 33.33 & 57.76 & 35.13 & 47.29 & 45.89 & 44.04 & 42.59 \\
InternVL3.5-8B & 50.13 & 36.28 & 58.91 & 40.17 & 48.15 & 44.14 & 42.48 & 41.06 \\
Qwen3-VL-8B & 50.99 & 32.20 & 62.63 & 40.08 & 51.89 & 48.56 & 46.59 & 44.78 \\
Ovis2.5-9B & 55.88 & 35.06 & 68.77 & 43.85 & 55.01 & 50.85 & 48.11 & 46.10 \\
GLM-4.1V-9B & 56.69 & 34.28 & 70.47 & 44.71 & 47.81 & 43.54 & 39.04 & 35.92 \\
Qwen3.5-9B & 64.50 & 58.07 & 70.28 & 44.07 & 59.41 & 55.84 & 53.14 & 51.13 \\
Qwen3.6-27B & 82.05 & 87.71 & 81.77 & 55.22 & 71.70 & 66.91 & 62.86 & 61.20 \\
\midrule
\multicolumn{9}{l}{\itshape Contextual reconstruction pretraining} \\
\corel{} (ours) & \textbf{85.19} & \textbf{92.71} & \textbf{84.10} & \textbf{56.22} & \textbf{84.31} & \textbf{83.90} & \textbf{83.81} & \textbf{83.55} \\
\bottomrule
\end{tabular}
}
\par\smallskip{\footnotesize\raggedright Bold: best among the evaluated open models. Exact model versions and references are in Appendix~\ref{app:models}.\par}
\end{table}

\paragraph{\mdseries \textbf{Results.}} We mask one to five regions, progressively reducing context. With one mask, the 7B-parameter CoReL scores 85.19 Micro, outperforming all evaluated open models, including the larger Qwen3.6-27B (82.05). With more masks, all models decline, but CoReL degrades more slowly: its lead over Qwen3.6-27B grows from 3.14 to 22.35 points with one to five masks (83.55 versus 61.20).

Single-mask scores are 92.71/84.10/56.22 on Easy/Medium/Hard targets, respectively; sparse numerical references remain challenging. For upper-bound context, the substantially larger commercial GPT-5.5-Pro reaches 97.03 and 94.29 in the single- and five-mask settings. This reference uses the API’s default tools, without matching size or compute.
Appendix~\ref{app:reasoning} examines the effects of holding targets fixed (Table~\ref{tab:shared_full}) and requiring units to match (Table~\ref{tab:unit_aware}).

\subsection{Numerical Rendering}
We evaluate Numerical Rendering on two axes: restored-value correctness through text readout, and visual preservation of unmasked content. A Qwen3-VL-8B-Instruct reader~\citep{qwen3vl} extracts target-crop numbers for comparison with ground truth: Score measures numerical proximity (Equation~\ref{eq:score}), and Exact is the percentage of exact numerical matches. PSNR, SSIM, and LPIPS measure unintended changes outside all target boxes.

\paragraph{\mdseries\textbf{Results.}} Table~\ref{tab:rendering_main} reports both input conditions on the full numerical benchmark.
\begin{table}[t]
\centering
\caption{Numerical Rendering on the full numerical benchmark. Numerical recovery compares target-crop readout with ground-truth values; preservation metrics exclude all target boxes.}
\label{tab:rendering_main}
{\footnotesize
\setlength{\tabcolsep}{4pt}
\begin{tabular}{@{}lrrrrr@{}}
\toprule
\multirow{2}{*}{Model} & \multicolumn{2}{c}{Numerical recovery} & \multicolumn{3}{c}{Visual preservation} \\
\cmidrule(lr){2-3}\cmidrule(l){4-6}
 & Score $\uparrow$ & Exact (\%) $\uparrow$ & PSNR $\uparrow$ & SSIM $\uparrow$ & LPIPS $\downarrow$ \\
\midrule
\multicolumn{6}{l}{\itshape Context-only (infer and render)} \\
LongCat-Image-Edit & 3.65 & 0.41 & 21.06 & 0.9051 & 0.0875 \\
FireRed-Image-Edit-1.1 & 22.56 & 1.61 & 17.03 & 0.8208 & 0.2292 \\
Qwen-Image-Edit-2511 & 14.63 & 0.86 & 18.06 & 0.8481 & 0.1464 \\
\corel{} (ours) & \textbf{75.51} & \textbf{55.67} & \textbf{36.42} & \textbf{0.9860} & \textbf{0.0048} \\
\midrule
\multicolumn{6}{l}{\itshape Value-conditioned (correct target values supplied)} \\
LongCat-Image-Edit & 29.20 & 24.42 & 23.59 & 0.9265 & 0.0569 \\
FireRed-Image-Edit-1.1 & 44.64 & 31.81 & 17.39 & 0.8547 & 0.1887 \\
Qwen-Image-Edit-2511 & 59.83 & 51.13 & 19.91 & 0.8724 & 0.1148 \\
\corel{} (ours) & \textbf{82.78} & \textbf{78.85} & \textbf{36.97} & \textbf{0.9865} & \textbf{0.0038} \\
\bottomrule
\end{tabular}
}
\end{table}

In context-only completion, CoReL scores \textbf{75.51}, compared with 22.56 for the best baseline. To aid the public editors, we provide each target's ground-truth value in the value-conditioned setting, leaving only rendering and preservation. This consistently improves all three editors, but their best value-conditioned score, 59.83, remains below CoReL's context-only score. With matched value-conditioned inputs, CoReL reaches \textbf{82.78} with \textbf{78.85\%} exact matches. It also achieves the best preservation scores in both conditions. These results link learned element--context relationships to numerical recovery and localized visual expression. The reader's score on original crops is 86.55; normalized scores and full diagnostics are in Appendix~\ref{app:rendering}.

\subsection{Contextual Synthesis}
We evaluate Contextual Synthesis along three dimensions. For both target types, we measure visual fidelity to the reference. A bar can match its neighbors in style yet encode the wrong value, so we use scene graphs to assess chart-level consistency for Structural Targets. Since visually distinct icons can convey the same meaning, we assess contextual fit for Semantic Targets without a reference image.

\paragraph{\mdseries\textbf{Visual fidelity.}}
We compare target crops to isolate differences within the masked region. For Semantic Targets---human-recognizable objects (HROs)~\citep{infodet}---we evaluate both crops and whole images to account for changes to the surrounding chart. FID compares the generated and reference distributions at both scales~\citep{fid}.
\begin{table}[t]
\vspace{-40pt}
\centering
\caption{Contextual Synthesis with title conditioning. Structural Targets comprise 200 chart elements across four classes; Semantic Targets comprise one HRO in each of 219 images. All models receive the masked image and its title.}
\label{tab:synthesis_main}
{\footnotesize
\setlength{\tabcolsep}{3pt}
\begin{tabular}{@{}lrrrrrrr@{}}
\toprule
Model & \multicolumn{4}{c}{Structural Targets: crop region} & \multicolumn{3}{c}{Semantic Targets} \\
\cmidrule(lr){2-5}\cmidrule(l){6-8}
 & MAE $\downarrow$ & LPIPS $\downarrow$ & CLIP-I $\uparrow$ & DINO $\uparrow$ & Full FID $\downarrow$ & Crop FID $\downarrow$ & Crop DISTS $\downarrow$ \\
\midrule
Qwen-Image-Edit-2511 & 43.46 & 0.4199 & 0.8318 & 0.5876 & 27.71 & 236.25 & 0.5662 \\
FireRed-Image-Edit-1.1 & 64.73 & 0.6364 & 0.7746 & 0.4251 & 36.48 & 239.32 & 0.5876 \\
LongCat-Image-Edit & 65.68 & 0.6224 & 0.7614 & 0.4195 & 26.31 & 235.33 & 0.5382 \\
\corel{} (ours) & \textbf{20.26} & \textbf{0.2390} & \textbf{0.8624} & \textbf{0.6588} & \textbf{21.00} & \textbf{118.70} & \textbf{0.3638} \\
\bottomrule
\end{tabular}
}
\par\smallskip{\footnotesize\raggedright Full: completed whole image. Crop: target region. Full metrics and caption-assisted results are in Appendix~\ref{app:synthesis}.\par}
\end{table}

Given the masked chart and its title (Table~\ref{tab:synthesis_main}), CoReL leads on all seven crop metrics for Structural Targets (Appendix~\ref{app:structural_targets}), reducing MAE from the best baseline's 43.46 to \textbf{20.26}. For Semantic Targets, CoReL reduces whole-image FID from 26.31 to \textbf{21.00} and crop FID from 235.33 to \textbf{118.70}. To test how much explicit descriptions help, we give baseline editors VLM captions of the unmasked image or target object. Object captions lower the best baseline crop FID to 136.31, still above CoReL's title-conditioned result (Appendix~\ref{app:semantic_targets}, Table~\ref{tab:cs_crop}).

\paragraph{\mdseries\textbf{Chart-level consistency.}}
We use ChartEval~\citep{charteval} to assess data fidelity, geometric structure, and semantic alignment. For the 200 Structural Targets, we parse the complete generated and reference charts into scene graphs using the GPT-5.5 API. GraphBERT Score measures semantic similarity through precision, recall, and F1. Hallucination and Omission Rates quantify spurious or incorrect information and missing critical elements, respectively. Normalized approximate Graph Edit Distance (GED) measures structural differences.
\begin{table}[!htbp]
\centering
\caption{ChartEval on complete generated charts for the 200 Structural Targets, using GPT-5.5 for scene-graph parsing. Bold denotes the best result in each column.}
\label{tab:cs_charteval}
{\footnotesize
\setlength{\tabcolsep}{4pt}
\begin{tabular*}{\linewidth}{@{\extracolsep{\fill}}lrrrrrr@{}}
\toprule
Model & \multicolumn{3}{c}{GraphBERT Score $\uparrow$} & Hallucination & Omission & Norm. approx. \\
\cmidrule(lr){2-4}
 & Precision & Recall & F1 & (\%) $\downarrow$ & (\%) $\downarrow$ & GED $\downarrow$ \\
\midrule
Qwen-Image-Edit-2511 & 93.73 & 93.96 & 93.75 & 32.22 & 34.53 & 0.6375 \\
FireRed-Image-Edit-1.1 & 91.53 & 91.76 & 91.52 & 36.79 & 41.03 & 0.7607 \\
LongCat-Image-Edit & 94.63 & 94.75 & 94.61 & 29.49 & 32.72 & 0.6021 \\
\corel{} (ours) & \textbf{96.54} & \textbf{96.83} & \textbf{96.64} & \textbf{23.57} & \textbf{23.84} & \textbf{0.4449} \\
\bottomrule
\end{tabular*}
}
\end{table}

CoReL leads on all four metrics (Table~\ref{tab:cs_charteval}). Relative to LongCat-Image-Edit, the strongest baseline, CoReL raises GraphBERT F1 from 94.61 to 96.64 and lowers GED from 0.6021 to 0.4449. Hallucination and Omission Rates fall by 5.92 and 8.88 percentage points, respectively.

\paragraph{\mdseries\textbf{Contextual fit.}}
We adapt the MLLM-as-a-Judge framework of \citet{mllm_edit_judge} to 50 randomly sampled Semantic Targets. GPT-5.5, Claude Opus 5, and Gemini 3.8 Flash independently rate each completion using the masked chart, the generated chart, and an enlarged crop of the generated region, without a reference image.

Each judge scores context relevance (CR), information expression (IE), style consistency (SC), layout fit (LF), rendering quality (RQ), and outside-region preservation (OP) from 1 to 7 (higher is better). A region filled only with background, chart marks, or text counts as a missing icon and receives 1 on CR, IE, and RQ. We report per-judge means over the 50 examples for each model and dimension (Appendix~\ref{app:cs_judge}).
\begin{table}[!htbp]
\centering
\caption{Reference-free MLLM-as-a-Judge evaluation on 50 Semantic Targets. Scores are means on a 1--7 scale ($\uparrow$); bold denotes the best result per judge and dimension.}
\label{tab:cs_judge}
{\footnotesize
\setlength{\tabcolsep}{4pt}
\begin{tabular*}{\linewidth}{@{\extracolsep{\fill}}llrrrrrr@{}}
\toprule
Judge & Model & CR & IE & SC & LF & RQ & OP \\
\midrule
\multirow{4}{*}{GPT-5.5}
 & Qwen-Image-Edit-2511 & 1.00 & 1.00 & 1.02 & 1.02 & 1.04 & 4.56 \\
 & FireRed-Image-Edit-1.1 & 1.00 & 1.00 & 1.12 & 1.24 & 1.08 & 2.62 \\
 & LongCat-Image-Edit & 1.00 & 1.00 & 1.04 & 1.00 & 1.00 & 5.66 \\
 & \corel{} (ours) & \textbf{6.18} & \textbf{5.82} & \textbf{5.52} & \textbf{6.32} & \textbf{5.92} & \textbf{6.92} \\
\midrule
\multirow{4}{*}{Claude Opus 5}
 & Qwen-Image-Edit-2511 & 1.02 & 1.00 & 1.50 & 1.28 & 1.04 & 3.46 \\
 & FireRed-Image-Edit-1.1 & 1.04 & 1.00 & 1.22 & 1.32 & 1.00 & 1.84 \\
 & LongCat-Image-Edit & 1.02 & 1.00 & 1.78 & 1.18 & 1.04 & 4.14 \\
 & \corel{} (ours) & \textbf{5.26} & \textbf{4.58} & \textbf{4.20} & \textbf{5.60} & \textbf{4.06} & \textbf{6.86} \\
\midrule
\multirow{4}{*}{Gemini 3.8 Flash}
 & Qwen-Image-Edit-2511 & 1.34 & 1.34 & 1.54 & 1.50 & 1.44 & 4.44 \\
 & FireRed-Image-Edit-1.1 & 1.28 & 1.28 & 1.34 & 1.40 & 1.32 & 2.68 \\
 & LongCat-Image-Edit & 1.28 & 1.28 & 1.44 & 1.42 & 1.38 & 5.34 \\
 & \corel{} (ours) & \textbf{5.14} & \textbf{4.78} & \textbf{4.60} & \textbf{5.90} & \textbf{4.94} & \textbf{6.60} \\
\bottomrule
\end{tabular*}
}
\par\smallskip{\footnotesize\raggedright CR: context relevance; IE: information expression; SC: style consistency; LF: layout fit; RQ: rendering quality; OP: outside-region preservation.\par}
\end{table}

\begin{figure}[t]
  \centering
  \includegraphics[pagebox=cropbox,width=\linewidth]{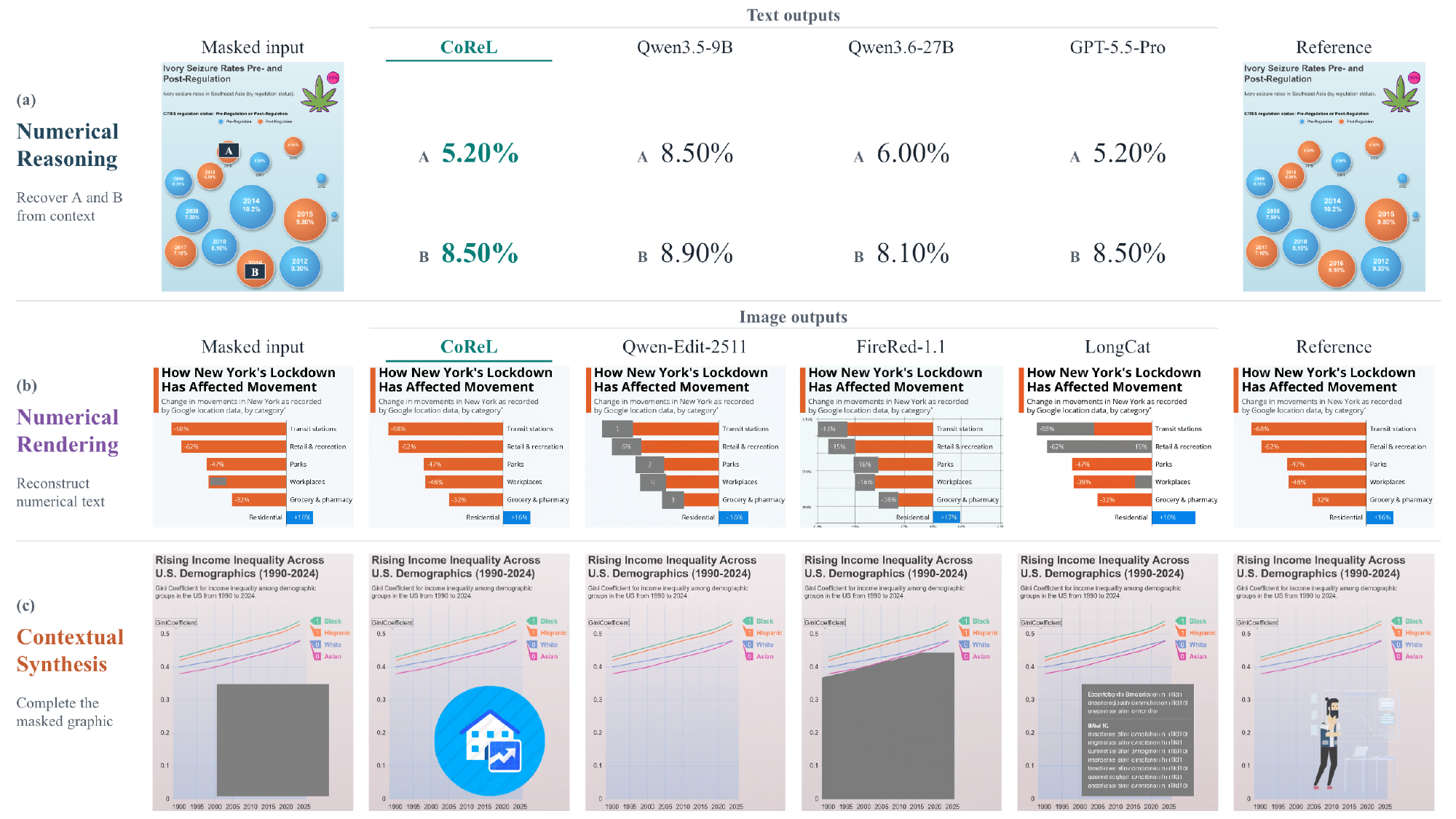}
    \vspace{-20pt}\caption{Qualitative results across the three tasks. Numerical Reasoning predicts missing values as text. Numerical Rendering restores labels within the image. Contextual Synthesis completes a masked graphical region. CoReL uses visible context for localized completions; public editors can leave masks unfilled or introduce unrelated content. More examples appear in Appendix~\ref{app:qualitative}.}
  \label{fig:qualitative}
\end{figure}

All three judges rank CoReL first on all six dimensions (Table~\ref{tab:cs_judge}). CoReL scores 5.14--6.18 on CR and 4.58--5.82 on IE. Baseline editors often omit the icon (Figure~\ref{fig:qualitative}, third row) and score at most 1.34 on either dimension. OP scores of 6.60--6.92 indicate strong preservation of the surrounding chart. Figures~\ref{fig:appendix_contextual_synthesis}--\ref{fig:appendix_contextual_synthesis_2} show examples of both target types.

\begin{figure}[t]
\vspace{-30pt}
  \centering
    \includegraphics[pagebox=cropbox,width=\linewidth]{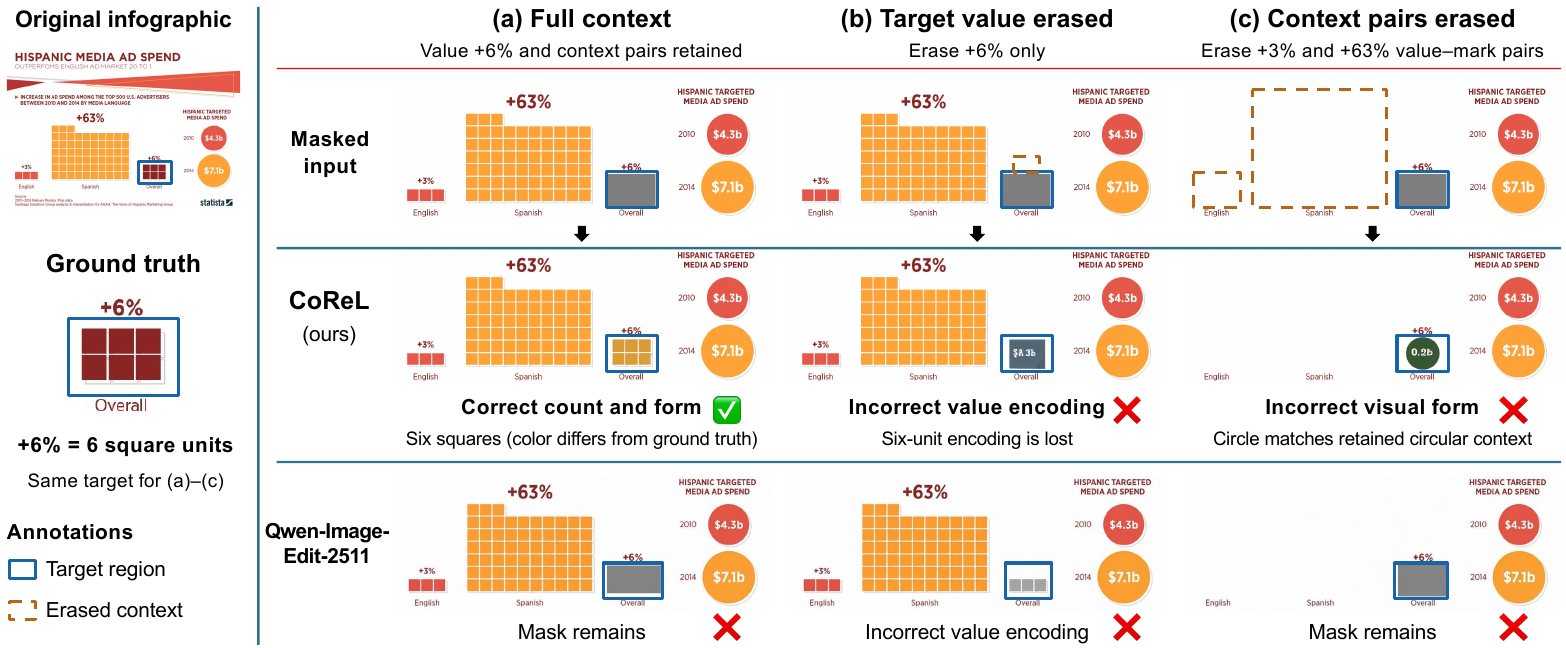}
  \vspace{-20pt}
  \caption{Context ablation with a fixed target. The ground truth is six square units. We vary the visible evidence: (a) full context; (b) target value erased; (c) neighboring value--mark pairs erased. Figure~\ref{fig:supp_context_ablations} in Appendix~\ref{app:qualitative} shows the same conditions for hearts and person icons.}
  \label{fig:ablation_vis}
\end{figure}
\subsection{Context ablation}
\label{sec:context_ablation}
To distinguish the roles of the target value and neighboring value--mark pairs, we hold the masked target fixed and vary which cues remain visible (Figure~\ref{fig:ablation_vis}).

With full context (a), $+6\%$ and surrounding value--mark pairs are available: CoReL renders six orange squares, matching the reference count and form despite differing in color; Qwen-Image-Edit-2511 leaves the mask unfilled. However, erasing only $+6\%$ (b) removes the explicit quantity cue and breaks the six-unit encoding. Furthermore, erasing the $+3\%$ and $+63\%$ value--mark pairs on the left while retaining $+6\%$ (c) removes square-based examples; CoReL instead produces a circle, consistent with the remaining circular encodings on the right. This suggests CoReL uses relevant context during inference: the target value guides quantity, while surrounding value--mark pairs guide visual form.

\subsection{Transfer to chart question answering}
\label{sec:transfer}
We test whether Numerical Reasoning pretraining improves chart QA and how it compares with chart-to-table pretraining at matched image exposure. We evaluate BAGEL and Qwen3.5-4B~\citep{bagel,qwen35four} on ChartGalaxy and EncQA~\citep{chartgalaxy,encqa}. ChartGalaxy tests in-domain transfer. EncQA tests how well models interpret and compare values encoded by position, length, area, and color in a chart domain unseen during pretraining and QA SFT. We report results on the question categories listed in Table~\ref{tab:transfer_main}, with Overall computed over these categories. For ChartGalaxy, we evaluate single-image questions only, as our QA SFT data contain no multi-image examples and such questions would not accurately reflect model performance.

For each backbone, we compare QA SFT alone with QA SFT after ChartAst or CoReL pretraining, holding the QA data and fine-tuning schedule fixed. Both pretraining runs use the same InfoContext images and process about 3.2M image samples each. ChartAst~\citep{meng-etal-2024-chartassistant} predicts the full table from each unmasked chart, using the markdown tables released with the source charts as targets. We pretrain CoReL for 25k steps on the full 1.7M-image corpus, masking one to six values per image. Since ChartGalaxy’s training QA annotations were not publicly released, we annotate its training images following the original QA-generation protocol~\citep{chartgalaxy}. Each SFT run uses 140k images and processes a total of 1.28M QA training samples over 15k steps (Appendix~\ref{app:transfer}).
\begin{table}[t]
\centering
\caption{Transfer to chart QA. Base denotes the original backbone. ChartAst and \corel{} use chart-to-table and Numerical Reasoning pretraining, respectively, followed by QA SFT. Bold denotes the best accuracy (\%, $\uparrow$) per backbone and column.}
\label{tab:transfer_main}
{\scriptsize
\setlength{\tabcolsep}{3pt}
\begin{tabular*}{\linewidth}{@{\extracolsep{\fill}}lrrrrrr@{\hspace{9pt}}rrrrr@{}}
\toprule
Training & \multicolumn{6}{c}{ChartGalaxy} & \multicolumn{5}{c}{EncQA} \\
\cmidrule(lr){2-7}\cmidrule(l){8-12}
 & Overall & Calc. & Comp. & Count & Ident. & Trend & Overall & CV & CVR & FV & FE \\
\midrule
\multicolumn{12}{l}{\itshape BAGEL} \\
Base & 62.10 & 45.27 & \textbf{85.46} & 31.64 & 72.65 & 87.07 & 73.33 & 70.00 & 58.67 & 56.22 & 97.56 \\
QA SFT & 70.14 & 63.16 & 84.09 & 32.37 & 80.85 & \textbf{95.69} & 67.04 & 61.67 & 56.00 & 44.44 & 96.89 \\
ChartAst & 71.03 & 58.37 & 84.28 & 39.86 & \textbf{84.20} & 92.24 & 70.37 & 63.00 & 57.33 & 52.44 & 97.56 \\
\corel{} (ours) & \textbf{72.14} & \textbf{63.81} & 84.09 & \textbf{41.79} & 82.58 & 91.38 & \textbf{76.52} & \textbf{74.67} & \textbf{60.00} & \textbf{60.67} & \textbf{99.11} \\
\midrule
\multicolumn{12}{l}{\itshape Qwen3.5-4B} \\
Base & 33.67 & 24.90 & 37.33 & 18.36 & 43.21 & 46.55 & 74.96 & 64.33 & 66.00 & 65.56 & 94.44 \\
QA SFT & 74.65 & 66.93 & 89.19 & 38.89 & 85.81 & 91.38 & 78.67 & 67.67 & 74.00 & 68.89 & 97.33 \\
ChartAst & 75.44 & 66.80 & \textbf{89.98} & 45.65 & 84.67 & 93.97 & 78.15 & 70.00 & 71.33 & 66.89 & 97.11 \\
\corel{} (ours) & \textbf{76.82} & \textbf{67.83} & 89.59 & \textbf{49.03} & \textbf{86.45} & \textbf{94.83} & \textbf{82.89} & \textbf{75.67} & \textbf{76.67} & \textbf{74.44} & \textbf{98.22} \\
\bottomrule
\end{tabular*}
}
\par\smallskip{\footnotesize\raggedright Calc.: Calculation; Comp.: Comparison; Count: Counting; Ident.: Identification.\par CV: Correlate Values; CVR: Correlate Values Relative; FV: Filter Values; FE: Find Extrema.\par}
\end{table}

CoReL improves overall accuracy over QA SFT alone by 2.00/2.17 percentage points on ChartGalaxy and 9.48/4.22 on EncQA for BAGEL/Qwen, respectively (Table~\ref{tab:transfer_main}). CoReL outperforms ChartAst by a larger margin on EncQA (6.15/4.74 points) than on ChartGalaxy (1.11/1.38 points). Counting and value filtering also improve on both backbones, supporting transfer from masked reconstruction to broader chart reasoning. Gains vary across individual tasks (Appendix~\ref{app:transfer}); Figure~\ref{fig:chart_qa_transfer} illustrates ChartGalaxy counting questions and the four evaluated EncQA question types.

\section{Conclusion}
CoReL formulates infographic learning as reconstruction of elements from their context. Its three tasks connect numerical inference, visual expression, and graphical compatibility, supported by InfoContext and InfoContext-Bench. Joint training improves reconstruction over the evaluated open baselines, while Numerical Reasoning pretraining improves chart QA on two model families under identical QA SFT data. These results support element-level reconstruction as a practical way to learn relationships that matter for both understanding and generation.

\FloatBarrier
\label{end:main}
\clearpage
\section*{Reproducibility Statement}
Section~\ref{sec:method} defines the tasks and objective, and Section~\ref{sec:data} describes InfoContext and InfoContext-Bench. Appendix~\ref{app:implementation} specifies data separation, masking, joint-training settings, and model versions. Appendix~\ref{app:metrics} defines evaluation, Appendices~\ref{app:reasoning}--\ref{app:transfer} provide detailed results, and Appendix~\ref{app:prompts} gives the evaluation instructions. InfoContext and InfoContext-Bench will be publicly available.

\section*{AI Use Statement}
AI tools assisted with manuscript organization, language revision, literature discovery, figure formatting, and LaTeX preparation. OCR and multimodal models also support element annotation, sampling metadata, QA-data generation, auxiliary captions, and numerical readout; their roles are described in the paper.

\section*{Ethics Statement}
This work uses existing infographic datasets and inherited or automatically constructed element labels. Automatically produced transcriptions and generated numerical content can contain errors. Visually plausible chart completion should not be treated as independently verified data.

\bibliography{references}
\bibliographystyle{iclr2027_conference}
\clearpage
\appendix
\section{Data Construction and Experimental Setup}
\label{app:implementation}
\subsection{Constructing InfoContext}
InfoContext turns existing infographic images into supervision for element reconstruction. The synthetic ChartGalaxy images provide a large and diverse source of chart layouts \citep{chartgalaxy}. DeepSeek-OCR-2 extracts text boxes and their transcriptions, while Qwen3.6-27B detects graphical elements \citep{deepseekocr2,qwen36}. Filtering and merging the outputs yield numerical-text regions and graphical regions. Numerical-text regions can supply either text targets or image targets; graphical regions supply image targets. InfoDet provides the element taxonomy and human annotations used for graphical reconstruction \citep{infodet}. In addition to the 1.7M-image corpus, Contextual Synthesis training uses 45k annotated images from the public InfoDet dataset; these are not counted in the 1.7M.

The corpus contains 1.7M source images, 27M numerical-text boxes, and 22M graphical boxes. These counts distinguish source images from regions: masking different subsets of the regions can produce multiple training examples from one image. Original pixels supply the image reconstruction targets, and numerical transcriptions supply text targets. The supervision is self-supervised with respect to the withheld image content, while element localization and transcription rely on external annotation models or inherited annotations.

\subsection{Benchmark sampling and separation}
The numerical benchmark includes 378 synthetic images sampled across 15 categories of the official ChartGalaxy QA evaluation split and 779 real images. To diversify real-image sampling, a VLM assigns interaction type, recoverability, and constraint type to a pool of 59k images; sampling is balanced across combinations of these attributes. The numerical targets are manually annotated and assigned to Easy, Medium, or Hard, with counts in Table~\ref{tab:benchmark_counts}. Both Numerical Reasoning and Numerical Rendering use the full set of 1,157 images and 5,353 boxes.

Graphical benchmark construction uses InfoDet's existing human annotations. We extract DINOv2 features, cluster the images, select a representative from each cluster, and sample the test set from these representatives. This reduces visual redundancy before evaluation. The Structural evaluation contains 200 targets, with 50 each for bars, areas under lines, lines, and stacked bars. In the annotation vocabulary these correspond to \texttt{bar\_mark}, \texttt{area-under-line\_mark}, \texttt{line\_mark}, and \texttt{stacked-bar\_mark}. The Semantic evaluation contains 219 images and one selected target per image. The two groups are reported separately.

All benchmark images are excluded from reconstruction training and QA SFT. ChartGalaxy real images are never included in training, and the synthetic numerical test images belong to the official evaluation split. The graphical test images selected after feature clustering are likewise held out from training.

\subsection{Masking and optimization}
For Numerical Reasoning and Numerical Rendering, training randomly masks one to six numerical boxes while retaining at least three numerical boxes as visible context. Contextual Synthesis randomly masks one to four graphical boxes. If their union exceeds 25\% of the image area, selected boxes are dropped until the limit is satisfied, except that at least one target is retained even if that target alone exceeds the limit. For the two image-output tasks, the existing chart title is randomly included as textual input. The target image is the original, unmasked infographic.

The three tasks are sampled at a 1:1:1 ratio. Numerical Reasoning contributes the cross-entropy term in Equation~\ref{eq:training}; Numerical Rendering and Contextual Synthesis contribute the two flow-matching terms. The main BAGEL model is trained for 60k steps on 128 GPUs with AdamW \citep{adamw}. The learning rate increases linearly during 500 warm-up steps to $2\times10^{-5}$ and remains constant thereafter. AdamW uses $\beta=(0.9,0.95)$, $\epsilon=10^{-15}$, and zero weight decay. Training uses token packing rather than a fixed example batch size: each GPU rank has a soft target of 32,768 tokens and a hard limit of 36,864 tokens. These settings describe the three-task joint-training experiment.

For transfer, we use separate checkpoints and identical QA SFT data within each backbone. CoReL pretraining for QA uses only Numerical Reasoning.

\subsection{Models and naming}
\label{app:models}
Table~\ref{tab:models} lists the exact evaluated model variants and their references. Compact names are used where figure or table space is limited. In image comparisons, \emph{Qwen-Edit-2511}, \emph{FireRed-1.1}, and \emph{LongCat} refer to Qwen-Image-Edit-2511, FireRed-Image-Edit-1.1, and LongCat-Image-Edit, respectively. \emph{CoReL} denotes our task-trained BAGEL model.

BAGEL has two expert branches with 7B active and 14B total language-model parameters \citep{bagel}. The 7B designation in comparisons refers to active parameters; it is not a claim that the full system contains only 7B parameters. Kimi-VL-A3B similarly names its active language-model parameter count \citep{kimi}. Released checkpoint names are retained for all models rather than treating their suffixes as a uniform measure of total system size.

GPT-5.5-Pro is queried through the API with the default tool configuration, with tool access left at its defaults. Its result is a commercial capability reference, not a controlled comparison of model size or inference compute. We do not infer its parameter count or attribute a particular answer to a specific tool call. Its scores are computed over the inputs for which the API returned a prediction (1,127, 1,105, 1,079, and 1,070 of the 1,157 images with two to five masks); all other models are scored on the full benchmark, with missing predictions counted as zero. CLI-7B introduces cross-layer vision-language fusion, and Granite-4.0-3B-Vision targets document and chart extraction \citep{cli,granite}. The remaining numerical baselines are general-purpose VLMs. The image-output baselines are evaluated with the supplied restoration instructions, including the assisted input conditions described below.

\begin{table}[!ht]
\centering
\caption{Model variants used in evaluation and data construction.}
\label{tab:models}
{\small
\setlength{\tabcolsep}{4pt}
\begin{tabular}{@{}ll@{}}
\toprule
Model / checkpoint & Reference \\
\midrule
BAGEL (7B active / 14B total) & \citet{bagel} \\
GPT-5.5-Pro & \citet{gpt55} \\
CLI-7B & \citet{cli} \\
Granite-4.0-3B-Vision & \citet{granite} \\
LLaVA-OneVision-2-8B-Instruct & \citet{llavaov2} \\
Kimi-VL-A3B-Thinking-2506 & \citet{kimi} \\
Qwen2.5-VL-7B-Instruct & \citet{qwen25vl} \\
MiniCPM-V-4.5 & \citet{minicpm45} \\
InternVL3.5-8B & \citet{internvl35} \\
Qwen3-VL-8B-Instruct & \citet{qwen3vl} \\
Ovis2.5-9B & \citet{ovis25} \\
GLM-4.1V-9B-Thinking & \citet{glm41v} \\
Qwen3.5-9B & \citet{qwen35} \\
Qwen3.6-27B & \citet{qwen36} \\
Qwen-Image-Edit-2511 & \citet{qwenedit} \\
FireRed-Image-Edit-1.1 & \citet{firered} \\
LongCat-Image-Edit & \citet{longcat} \\
\midrule
Qwen3.5-4B (downstream backbone) & \citet{qwen35four} \\
Qwen3.8-27B (QA generation) & \citet{qwen38} \\
DeepSeek-OCR-2 (text annotations) & \citet{deepseekocr2} \\
\bottomrule
\end{tabular}}
\end{table}

\FloatBarrier
\section{Evaluation Definitions}
\label{app:metrics}
\subsection{Numerical parsing and scoring}
We extract the leading signed numeral from each predicted string $\hat y_i$ and reference string $y_i$, denoting the valid parsed values by $\hat v_i$ and $v_i$, respectively. Commas are disambiguated as thousands separators or decimal separators; magnitude suffixes are not used to rescale the extracted number. If either string yields no valid numeral, the score is zero. Otherwise Equation~\ref{eq:score} computes numerical proximity on a 0--100 scale with $\epsilon=10^{-8}$. For target set $\mathcal T$,
\begin{equation}
 \operatorname{Micro}=\frac{1}{|\mathcal T|}\sum_{i\in\mathcal T}s(\hat v_i,v_i).
\end{equation}
Difficulty-level scores restrict this average to the corresponding targets. Exact match refers to equality of parsed numerical values, not character-level identity. For an input $j$ with targets $\mathcal T_j$, all-correct accuracy is
\begin{equation}
 \operatorname{AllCorrect}=\frac{100}{J}\sum_{j=1}^{J}
 \mathbf 1\!\left[\forall i\in\mathcal T_j,\ \hat v_i=v_i\ \text{and both values are valid}\right].
\end{equation}
All-correct accuracy gives no partial credit. Micro rewards numerical proximity. For single-mask Numerical Reasoning, we report Micro with and without unit matching (Table~\ref{tab:unit_aware}).

\subsection{Nested masks and shared targets}
Numerical Reasoning uses one to five masked targets. In multi-mask evaluation, $n$ is a maximum: inputs with fewer available targets mask those available. Consequently, increasing $n$ can change the number and difficulty distribution of scored boxes; aggregate Micro scores alone need not isolate the loss of context.

We construct nested masks so that the two-target condition's targets are retained when constructing the three-, four-, and five-target conditions. Shared-target evaluation scores the same common targets from the two-target condition under each masked input. All-correct accuracy instead requires every target in that input to be exactly recovered. Table~\ref{tab:shared_full} reports both views.

\subsection{Numerical image readout}
The image-output model generates a completed infographic. We crop the known target boxes and pass each crop to Qwen3-VL-8B-Instruct \citep{qwen3vl}; the reader does not receive the full infographic. Its numerical output is parsed and scored as above. We report the continuous score, exact-match percentage, and \emph{has number}, the percentage of crops yielding any valid numeral. Has number measures readability, not correctness.

On the original target crops the reader attains a mean score of 86.55. The normalized score is $100\times\operatorname{Score}/86.55$. This empirical reader reference contextualizes the readout error; it is not a strict upper bound for every possible generated font or image. Original and generated crops can induce different reader errors, so normalization does not remove all measurement uncertainty.

\subsection{Visual metrics and evaluated regions}
\label{app:visual_metrics}
For Numerical Rendering, PSNR, SSIM, and LPIPS compare the generated and reference images \emph{outside} the union of the requested target boxes. They measure preservation of unmasked content. Target-crop numerical readout separately evaluates the edited content.

For Structural Targets, we measure visual fidelity on the reconstructed \emph{target crops} and chart-level consistency on the complete generated and reference charts using ChartEval (Table~\ref{tab:cs_charteval}). For Semantic Targets, crop metrics isolate the reconstructed object, while whole-image metrics also reflect preservation of the surrounding chart. Reference-free judgments assess the contextual fit of generated icons (Table~\ref{tab:cs_judge}).

MAE is mean absolute pixel error on the 0--255 scale and uses no learned model. PSNR measures pixel fidelity in decibels. SSIM measures local structural similarity \citep{ssim}, using the windowed \texttt{scikit-image} implementation with the window size clamped to the available crop dimensions \citep{skimage}. LPIPS uses an AlexNet backbone \citep{lpips}; DISTS measures deep structure and texture similarity using the \texttt{piq} implementation \citep{dists,piq}. CLIP-I is cosine similarity between CLIP image embeddings \citep{clip}; DINO is cosine similarity between DINOv2 embeddings \citep{dinov2}. Lower MAE, LPIPS, and DISTS are better; higher PSNR, SSIM, CLIP-I, and DINO are better.

For Semantic Targets, FID compares feature distributions, and CLIP-FID applies a Fr\'echet distributional comparison in CLIP feature space \citep{fid,clip}. Lower values are better. CLIP-FID is distinct from CLIP-I, which is a paired cosine similarity. On a small set of 219 HRO targets, distributional metrics are interpreted alongside paired perceptual and pixel measures.

\clearpage
\section{Additional Qualitative Results}
\label{app:qualitative}
\begin{figure}[!ht]
  \centering
  \includegraphics[pagebox=cropbox,width=\linewidth,height=0.76\textheight,keepaspectratio]{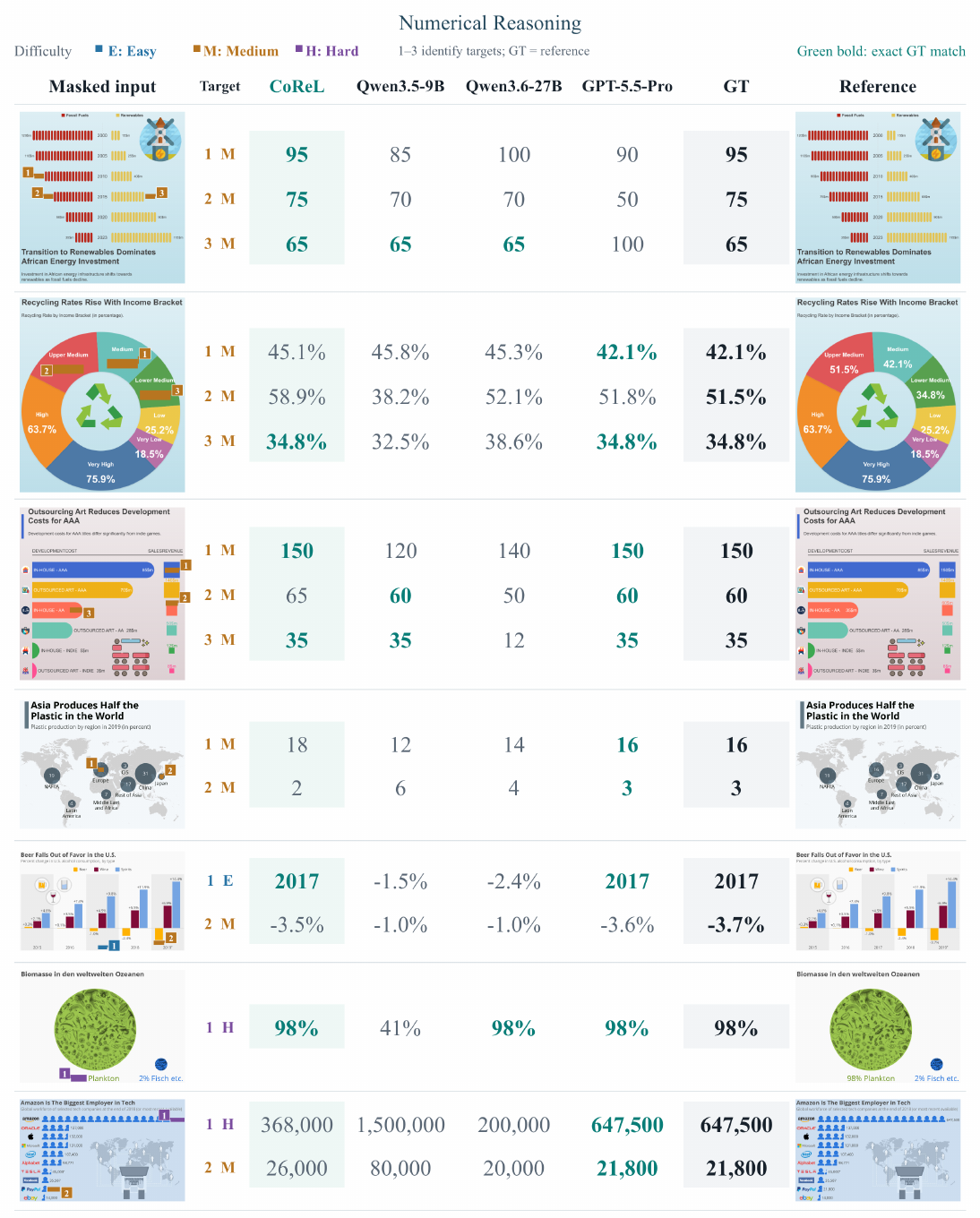}
  \caption{Numerical Reasoning examples. Targets span Easy, Medium, and Hard. Numbers link masked regions to prediction rows; green bold values exactly match the reference. CoReL can recover multiple missing values, while precise estimation remains difficult for some encodings.}
  \label{fig:appendix_nr_vis}
\end{figure}

\begin{figure}[!ht]
  \centering
  \includegraphics[pagebox=cropbox,width=\linewidth,height=0.84\textheight,keepaspectratio]{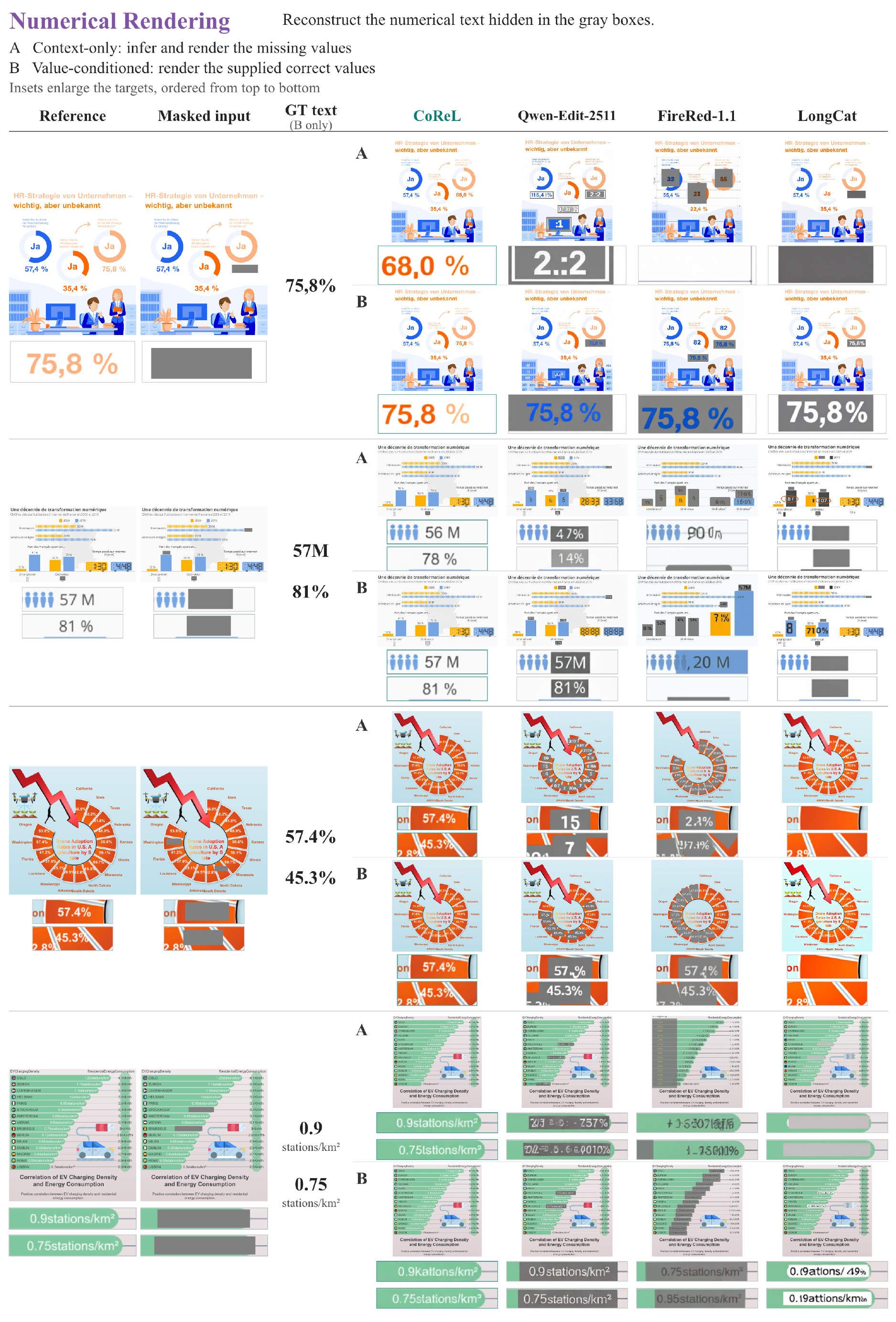}
  \caption{Numerical Rendering examples. Context-only (A) requires inferring and rendering the missing values; value-conditioned (B) supplies the correct values. Insets enlarge target regions. CoReL better preserves numerical labels and surrounding content, while baselines can misrender supplied values or alter unmasked regions.}
  \label{fig:appendix_numerical_rendering}
\end{figure}

\begin{figure}[!ht]
  \centering
  \includegraphics[pagebox=cropbox,width=\linewidth,height=0.85\textheight,keepaspectratio]{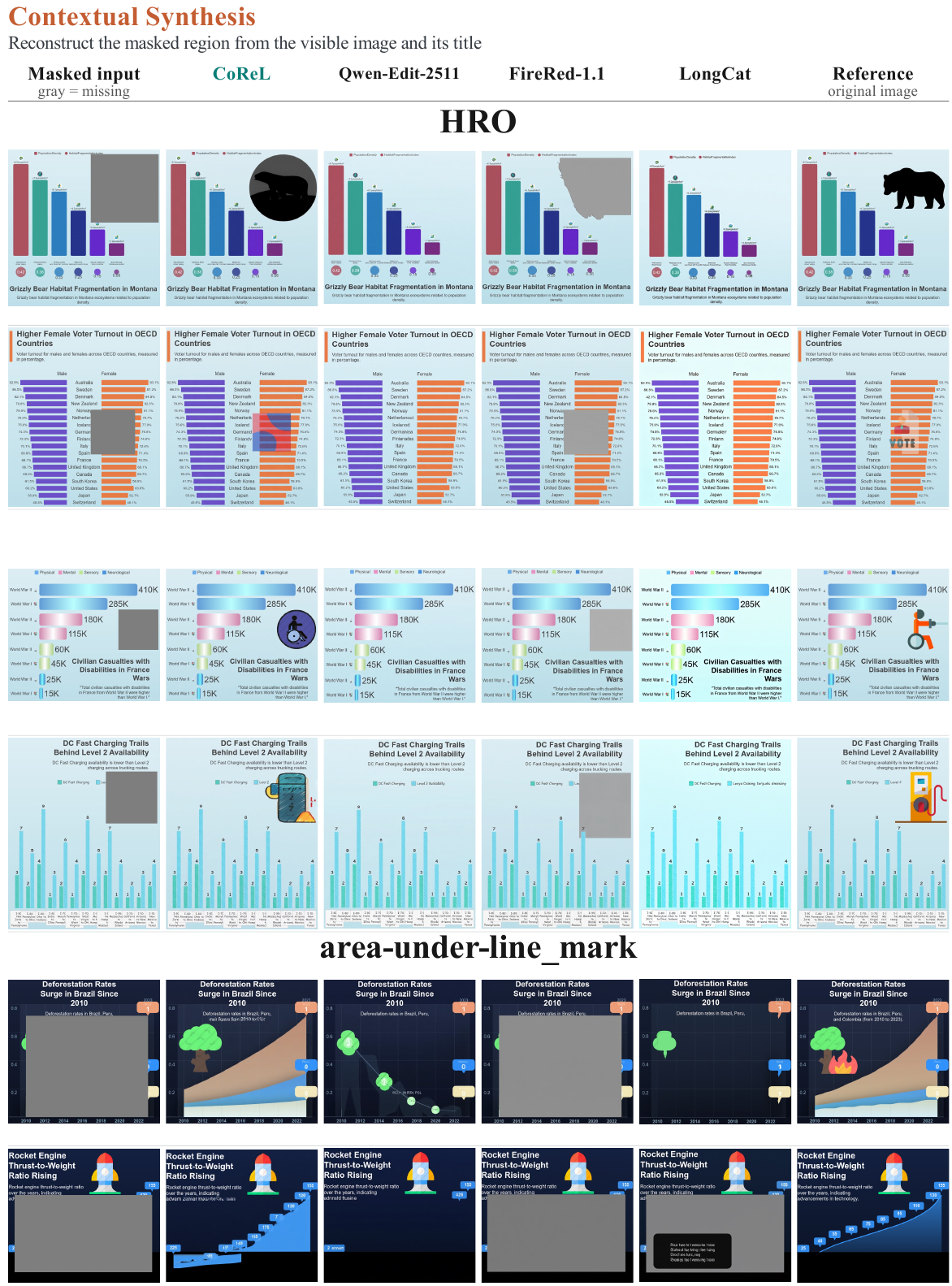}
  \caption{Contextual Synthesis examples. Models complete the masked graphical region using the visible infographic and its title. CoReL restores marks or pictorial content compatible with the context; baselines can leave the region incomplete or introduce structural changes. A suitable pictorial completion need not reproduce the reference exactly.}
  \label{fig:appendix_contextual_synthesis}
\end{figure}

Figures~\ref{fig:appendix_nr_vis}--\ref{fig:appendix_contextual_synthesis_2} show examples of the three tasks. Figure~\ref{fig:supp_context_ablations} examines how numerical and visual cues guide pictograph reconstruction.
\clearpage
\clearpage
\clearpage
\begin{figure}[!ht]
  \centering
  \includegraphics[pagebox=cropbox,width=\linewidth,height=0.85\textheight,keepaspectratio]{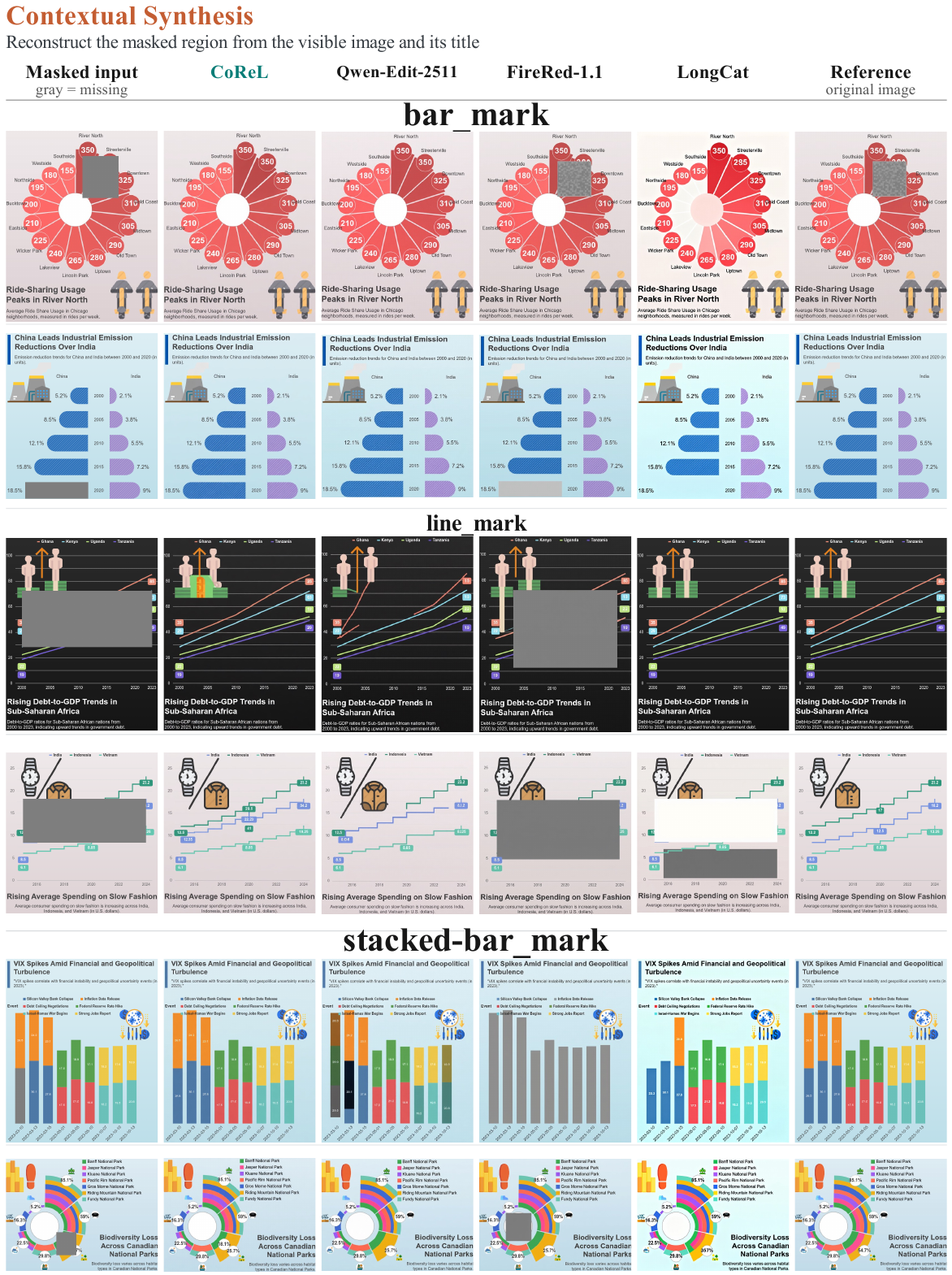}
  \caption{Contextual Synthesis examples (continued). Structural Targets span bars, lines, and stacked bars. All models complete the masked region using the visible infographic and its title.}
  \label{fig:appendix_contextual_synthesis_2}
\end{figure}
\clearpage
\begin{figure}[!ht]
  \centering
  \renewcommand{\thefigure}{S1}
  \renewcommand{\theHfigure}{S1}
  \includegraphics[page=1,pagebox=cropbox,width=\linewidth,height=0.84\textheight,keepaspectratio]{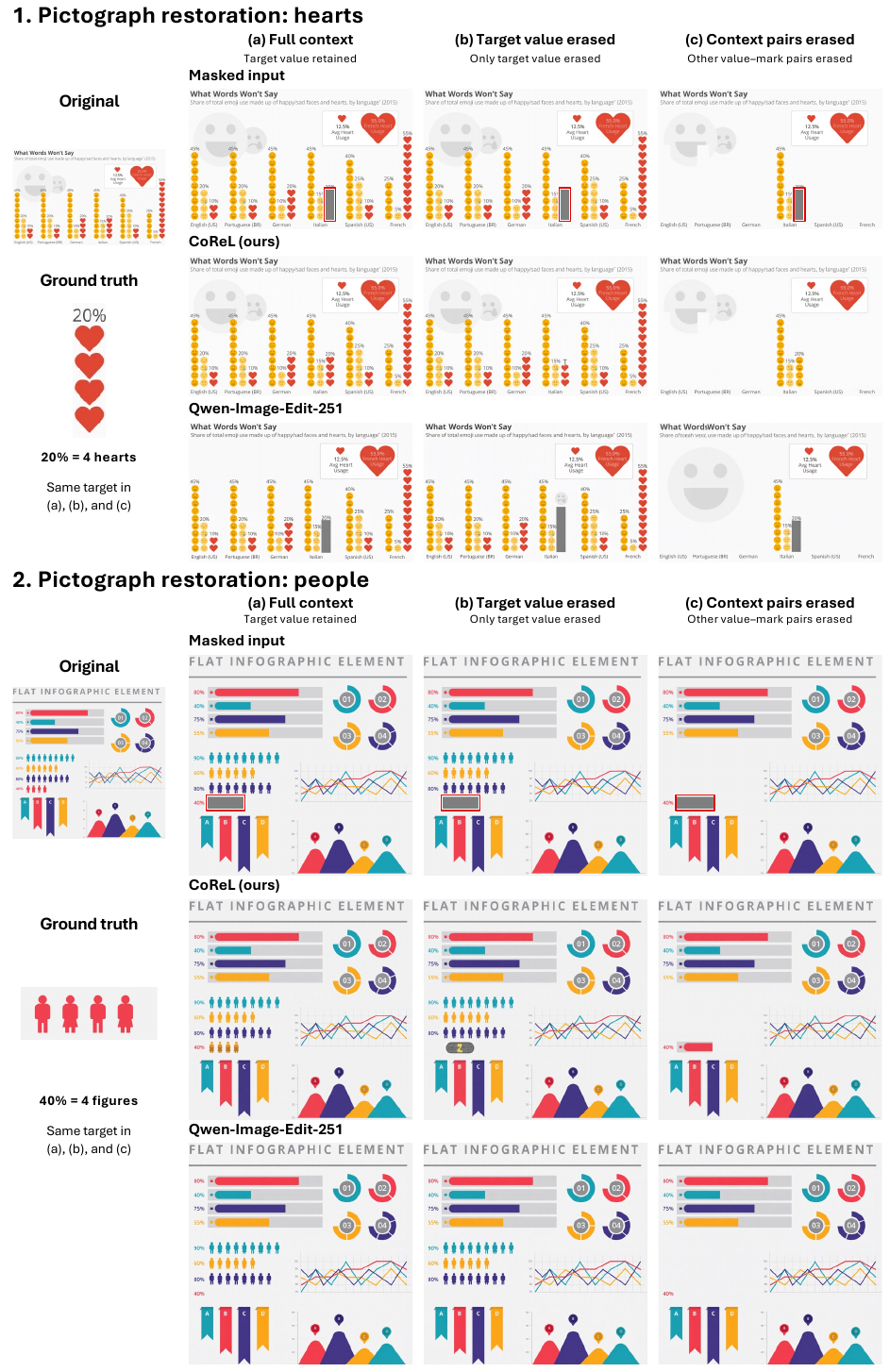}
  \caption{Context ablation on two pictographs. We compare \corel{} and Qwen-Image-Edit-2511 under the three conditions in Figure~\ref{fig:ablation_vis}. With full context (a), \corel{} restores four hearts (20\%) and four person icons (40\%). Erasing the target value (b) disrupts count recovery. When neighboring value--mark pairs are erased but the target value remains visible (c), \corel{} replaces the person icons with a bar. Red outlines indicate the masked targets.}
  \label{fig:supp_context_ablations}
  \addtocounter{figure}{-1}
\end{figure}
\clearpage
\section{Detailed Numerical Reasoning Results}
\label{app:reasoning}
Tables~\ref{tab:reasoning_1}--\ref{tab:reasoning_5} report Micro and difficulty-level scores at each mask limit. Our results use the BAGEL checkpoint after 60k steps of joint pretraining. The commercial reference is separated from the evaluated open models. CoReL achieves the best open-model score in every reported difficulty and mask condition.
\begin{table}[!ht]
\centering
\caption{Numerical Reasoning with one masked target per input. Bold denotes the best open-model score; the commercial reference is separated.}
\label{tab:reasoning_1}
{\small
\setlength{\tabcolsep}{4pt}
\begin{tabular}{@{}lrrrr@{}}
\toprule
Model & Micro & Easy & Medium & Hard \\
\midrule
GPT-5.5-Pro & 97.03 & 98.33 & 97.30 & 87.55 \\
\midrule
CLI-7B & 45.00 & 30.58 & 54.52 & 31.13 \\
Granite-4.0-3B-Vision & 46.48 & 31.17 & 56.36 & 33.79 \\
\midrule
LLaVA-OneVision-2-8B & 45.74 & 29.23 & 56.17 & 34.32 \\
Kimi-VL-A3B-2506 & 46.46 & 31.44 & 56.47 & 31.20 \\
Qwen2.5-VL-7B & 46.85 & 30.72 & 56.69 & 38.97 \\
MiniCPM-V-4.5 & 48.12 & 33.33 & 57.76 & 35.13 \\
InternVL3.5-8B & 50.13 & 36.28 & 58.91 & 40.17 \\
Qwen3-VL-8B & 50.99 & 32.20 & 62.63 & 40.08 \\
Ovis2.5-9B & 55.88 & 35.06 & 68.77 & 43.85 \\
GLM-4.1V-9B & 56.69 & 34.28 & 70.47 & 44.71 \\
Qwen3.5-9B & 64.50 & 58.07 & 70.28 & 44.07 \\
Qwen3.6-27B & 82.05 & 87.71 & 81.77 & 55.22 \\
\midrule
\corel{} (ours) & \textbf{85.19} & \textbf{92.71} & \textbf{84.10} & \textbf{56.22} \\
\bottomrule
\end{tabular}
}
\end{table}

\begin{table}[!ht]
\centering
\caption{Numerical Reasoning with up to 2 masked targets per input. Bold denotes the best open-model score; the commercial reference is separated.}
\label{tab:reasoning_2}
{\small
\setlength{\tabcolsep}{4pt}
\begin{tabular}{@{}lrrrr@{}}
\toprule
Model & Micro & Easy & Medium & Hard \\
\midrule
GPT-5.5-Pro & 95.95 & 96.48 & 95.98 & 88.09 \\
\midrule
CLI-7B & 44.29 & 34.99 & 49.84 & 31.51 \\
Granite-4.0-3B-Vision & 44.44 & 33.70 & 50.94 & 28.86 \\
\midrule
LLaVA-OneVision-2-8B & 45.67 & 35.41 & 51.54 & 34.06 \\
Kimi-VL-A3B-2506 & 39.05 & 31.73 & 43.71 & 26.12 \\
Qwen2.5-VL-7B & 48.24 & 37.21 & 54.43 & 36.85 \\
MiniCPM-V-4.5 & 47.29 & 39.78 & 52.30 & 31.97 \\
InternVL3.5-8B & 48.15 & 40.46 & 53.10 & 34.13 \\
Qwen3-VL-8B & 51.89 & 39.86 & 59.24 & 33.73 \\
Ovis2.5-9B & 55.01 & 43.41 & 61.97 & 38.73 \\
GLM-4.1V-9B & 47.81 & 40.17 & 52.58 & 35.25 \\
Qwen3.5-9B & 59.41 & 63.79 & 60.22 & 32.57 \\
Qwen3.6-27B & 71.70 & 78.09 & 72.05 & 40.55 \\
\midrule
\corel{} (ours) & \textbf{84.31} & \textbf{90.11} & \textbf{84.42} & \textbf{58.03} \\
\bottomrule
\end{tabular}
}
\end{table}

\FloatBarrier
\begin{table}[!ht]
\centering
\caption{Numerical Reasoning with up to 3 masked targets per input. Bold denotes the best open-model score; the commercial reference is separated.}
\label{tab:reasoning_3}
{\small
\setlength{\tabcolsep}{4pt}
\begin{tabular}{@{}lrrrr@{}}
\toprule
Model & Micro & Easy & Medium & Hard \\
\midrule
GPT-5.5-Pro & 95.21 & 96.17 & 95.34 & 88.49 \\
\midrule
CLI-7B & 42.52 & 32.48 & 48.30 & 31.69 \\
Granite-4.0-3B-Vision & 43.14 & 32.57 & 48.82 & 35.72 \\
\midrule
LLaVA-OneVision-2-8B & 43.29 & 34.14 & 48.56 & 33.24 \\
Kimi-VL-A3B-2506 & 32.48 & 29.05 & 35.42 & 19.39 \\
Qwen2.5-VL-7B & 44.84 & 34.69 & 50.56 & 35.11 \\
MiniCPM-V-4.5 & 45.89 & 38.49 & 50.90 & 30.55 \\
InternVL3.5-8B & 44.14 & 35.24 & 49.51 & 32.08 \\
Qwen3-VL-8B & 48.56 & 37.13 & 55.31 & 34.48 \\
Ovis2.5-9B & 50.85 & 39.40 & 57.77 & 35.21 \\
GLM-4.1V-9B & 43.54 & 36.58 & 47.93 & 32.30 \\
Qwen3.5-9B & 55.84 & 58.11 & 57.16 & 32.65 \\
Qwen3.6-27B & 66.91 & 72.70 & 66.72 & 42.50 \\
\midrule
\corel{} (ours) & \textbf{83.90} & \textbf{89.94} & \textbf{84.08} & \textbf{54.58} \\
\bottomrule
\end{tabular}
}
\end{table}

\begin{table}[!ht]
\centering
\caption{Numerical Reasoning with up to 4 masked targets per input. Bold denotes the best open-model score; the commercial reference is separated.}
\label{tab:reasoning_4}
{\small
\setlength{\tabcolsep}{4pt}
\begin{tabular}{@{}lrrrr@{}}
\toprule
Model & Micro & Easy & Medium & Hard \\
\midrule
GPT-5.5-Pro & 94.42 & 95.47 & 94.54 & 85.73 \\
\midrule
CLI-7B & 40.94 & 30.80 & 46.96 & 32.07 \\
Granite-4.0-3B-Vision & 40.92 & 29.46 & 47.51 & 33.02 \\
\midrule
LLaVA-OneVision-2-8B & 41.46 & 31.29 & 47.46 & 32.92 \\
Kimi-VL-A3B-2506 & 26.71 & 22.43 & 29.51 & 20.43 \\
Qwen2.5-VL-7B & 42.73 & 31.37 & 49.29 & 34.58 \\
MiniCPM-V-4.5 & 44.04 & 35.20 & 49.90 & 30.48 \\
InternVL3.5-8B & 42.48 & 32.87 & 48.26 & 33.41 \\
Qwen3-VL-8B & 46.59 & 34.17 & 54.19 & 33.68 \\
Ovis2.5-9B & 48.11 & 35.45 & 55.69 & 36.53 \\
GLM-4.1V-9B & 39.04 & 32.35 & 43.00 & 33.23 \\
Qwen3.5-9B & 53.14 & 53.42 & 54.88 & 35.01 \\
Qwen3.6-27B & 62.86 & 67.30 & 62.68 & 43.09 \\
\midrule
\corel{} (ours) & \textbf{83.81} & \textbf{90.11} & \textbf{83.72} & \textbf{54.07} \\
\bottomrule
\end{tabular}
}
\end{table}

\begin{table}[!ht]
\centering
\caption{Numerical Reasoning with up to 5 masked targets per input. Bold denotes the best open-model score; the commercial reference is separated.}
\label{tab:reasoning_5}
{\small
\setlength{\tabcolsep}{4pt}
\begin{tabular}{@{}lrrrr@{}}
\toprule
Model & Micro & Easy & Medium & Hard \\
\midrule
GPT-5.5-Pro & 94.29 & 95.63 & 94.26 & 85.27 \\
\midrule
CLI-7B & 39.65 & 28.41 & 46.52 & 30.79 \\
Granite-4.0-3B-Vision & 39.24 & 27.06 & 46.60 & 30.53 \\
\midrule
LLaVA-OneVision-2-8B & 40.16 & 28.17 & 47.44 & 31.22 \\
Kimi-VL-A3B-2506 & 24.19 & 20.66 & 27.06 & 14.51 \\
Qwen2.5-VL-7B & 41.22 & 28.51 & 48.96 & 31.56 \\
MiniCPM-V-4.5 & 42.59 & 32.22 & 49.66 & 27.31 \\
InternVL3.5-8B & 41.06 & 29.81 & 47.96 & 31.99 \\
Qwen3-VL-8B & 44.78 & 31.23 & 53.44 & 30.49 \\
Ovis2.5-9B & 46.10 & 32.90 & 54.35 & 33.97 \\
GLM-4.1V-9B & 35.92 & 27.86 & 40.78 & 30.33 \\
Qwen3.5-9B & 51.13 & 49.44 & 53.63 & 35.44 \\
Qwen3.6-27B & 61.20 & 65.42 & 61.30 & 38.39 \\
\midrule
\corel{} (ours) & \textbf{83.55} & \textbf{89.81} & \textbf{83.38} & \textbf{52.63} \\
\bottomrule
\end{tabular}
}
\end{table}

\clearpage
\begin{table}[!ht]
\centering
\caption{Nested-mask evaluation. Shared-target scores hold the scored targets fixed while removing more context. All-correct accuracy requires exact numerical recovery of every target in an input. Bold: best open-model result.}
\label{tab:shared_full}
{\footnotesize
\setlength{\tabcolsep}{3pt}
\begin{tabular}{@{}lrrrrrrrr@{}}
\toprule
Model & \multicolumn{4}{c}{Shared-target score $\uparrow$} & \multicolumn{4}{c}{All-correct accuracy (\%) $\uparrow$} \\
\cmidrule(lr){2-5}\cmidrule(l){6-9}
 & 2 & 3 & 4 & 5 & 2 & 3 & 4 & 5 \\
\midrule
GPT-5.5-Pro & 95.95 & 95.20 & 94.79 & 94.75 & 64.24 & 58.01 & 54.77 & 52.06 \\
\midrule
CLI-7B & 44.29 & 43.94 & 43.38 & 43.01 & 0.52 & 0.26 & 0.26 & 0.26 \\
Granite-4.0-3B-Vision & 44.44 & 44.12 & 42.78 & 41.95 & 0.78 & 0.78 & 0.78 & 0.69 \\
\midrule
LLaVA-OneVision-2-8B & 45.67 & 44.38 & 42.96 & 42.78 & 1.12 & 0.86 & 0.86 & 0.86 \\
Kimi-VL-A3B-2506 & 39.05 & 34.89 & 31.43 & 29.58 & 1.82 & 0.95 & 0.95 & 1.21 \\
Qwen2.5-VL-7B & 48.24 & 45.97 & 45.28 & 45.15 & 0.95 & 0.61 & 0.61 & 0.61 \\
MiniCPM-V-4.5 & 47.29 & 46.87 & 46.18 & 45.81 & 2.07 & 1.38 & 1.30 & 1.21 \\
InternVL3.5-8B & 48.15 & 45.57 & 44.79 & 44.18 & 1.99 & 1.38 & 1.21 & 1.38 \\
Qwen3-VL-8B & 51.89 & 50.20 & 49.26 & 48.56 & 2.16 & 1.64 & 1.64 & 1.64 \\
Ovis2.5-9B & 55.01 & 52.32 & 51.50 & 50.77 & 3.37 & 2.25 & 1.82 & 1.99 \\
GLM-4.1V-9B & 47.81 & 45.26 & 42.40 & 41.45 & 4.75 & 2.77 & 2.85 & 2.68 \\
Qwen3.5-9B & 59.41 & 58.18 & 56.53 & 56.07 & 8.82 & 6.22 & 5.10 & 5.19 \\
Qwen3.6-27B & 71.70 & 68.41 & 66.15 & 65.38 & 18.67 & 13.48 & 11.58 & 11.32 \\
\midrule
\corel{} (ours) & \textbf{84.31} & \textbf{83.39} & \textbf{83.15} & \textbf{82.48} & \textbf{39.84} & \textbf{34.31} & \textbf{32.24} & \textbf{29.30} \\
\bottomrule
\end{tabular}
}
\end{table}

\paragraph{\mdseries \textbf{Holding the scored targets fixed.}}
Changing the mask limit can change the difficulty distribution of the evaluated targets. We therefore keep the scored targets from the two-mask condition fixed while masking additional regions in the three- to five-mask conditions (Table~\ref{tab:shared_full}). From two to five masks, CoReL's shared-target score changes from 84.31 to 82.48, while Qwen3.6-27B drops from 71.70 to 65.38. Five-mask all-correct accuracy is also higher, 29.30\% versus 11.32\%. Thus the advantage persists when target identity is controlled and extends to exact joint recovery.

\paragraph{\mdseries Difficulty and context.}
Single-mask improvements over Qwen3.6-27B are 5.00 points on Easy, 2.33 on Medium, and 1.00 on Hard. Hard targets remain challenging despite the overall advantage. The gap widens when multiple labels are removed: at five masks, CoReL scores 83.55 overall versus 61.20 for Qwen3.6-27B. Shared-target scores in Table~\ref{tab:shared_full} confirm that this pattern is not solely due to changes in which targets are scored.

\paragraph{\mdseries Approximate versus exact recovery.}
CoReL's five-mask Micro score of 83.55 coexists with 29.30\% all-correct accuracy. The former gives partial credit for numerically close predictions; the latter requires exact recovery of all requested values. The two views distinguish useful numerical estimation from complete exact reconstruction.

\paragraph{\mdseries Unit-aware scoring.}
Predicting \texttt{57k} for \texttt{57M} recovers the numeral but misses the magnitude. We compare two scoring rules on the same single-mask predictions from CoReL and the two strongest open baselines (Table~\ref{tab:unit_aware}). Both use Equation~\ref{eq:score}, but the unit-aware rule assigns zero to any unit or magnitude suffix mismatch. Under this rule, CoReL leads Qwen3.6-27B overall (84.01 vs.\ 80.63) but trails on the 735 targets with other units, including magnitude suffixes (58.18 vs.\ 77.15).
\begin{table}[!ht]
\centering
\caption{Single-mask Numerical Reasoning by reference unit. Numeric scoring uses the parsed numeral (Table~\ref{tab:reasoning_main}). Unit-aware scoring requires a matching unit or suffix to earn credit. We report Micro scores ($\uparrow$). Bold denotes the best score under each rule.}
\label{tab:unit_aware}
{\footnotesize
\setlength{\tabcolsep}{3pt}
\begin{tabular*}{\linewidth}{@{\extracolsep{\fill}}lrrrrrrr@{}}
\toprule
 & & \multicolumn{2}{c}{Qwen3.5-9B} & \multicolumn{2}{c}{Qwen3.6-27B} & \multicolumn{2}{c}{\corel{} (ours)} \\
\cmidrule(lr){3-4}\cmidrule(lr){5-6}\cmidrule(l){7-8}
Reference label & Targets & Numeric & Unit-aware & Numeric & Unit-aware & Numeric & Unit-aware \\
\midrule
No unit & 3,230 (60.3\%) & 60.26 & 59.41 & 82.03 & 81.38 & \textbf{88.03} & \textbf{87.82} \\
Common units (\%, \$) & 1,388 (25.9\%) & 70.07 & 68.78 & 81.14 & 80.73 & \textbf{89.07} & \textbf{88.81} \\
Other units & 735 (13.7\%) & 72.62 & 63.64 & \textbf{83.83} & \textbf{77.15} & 65.35 & 58.18 \\
\midrule
Overall & 5,353 & 64.50 & 62.42 & 82.05 & 80.63 & \textbf{85.19} & \textbf{84.01} \\
\bottomrule
\end{tabular*}
}
\end{table}

\FloatBarrier

\section{Detailed Numerical Rendering Results}
\label{app:rendering}
Tables~\ref{tab:rendering_readout} and~\ref{tab:rendering_preservation} report the full numerical benchmark under both input conditions. Context-only inputs require inference and rendering; value-conditioned inputs explicitly bind the correct number to each target box. Each condition is applied to all four models.
\begin{table}[!ht]
\centering
\caption{Numerical Rendering: target-crop readout on 1,157 images and 5,353 boxes. The reader reference score is 86.55.}
\label{tab:rendering_readout}
{\footnotesize
\setlength{\tabcolsep}{4pt}
\begin{tabular}{@{}lrrrr@{}}
\toprule
Model & Score $\uparrow$ & Exact (\%) $\uparrow$ & Has number (\%) $\uparrow$ & Normalized $\uparrow$ \\
\midrule
\multicolumn{5}{l}{\itshape Context-only (infer and render)} \\
LongCat-Image-Edit & 3.65 & 0.41 & 13.58 & 4.22 \\
FireRed-Image-Edit-1.1 & 22.56 & 1.61 & 73.60 & 26.07 \\
Qwen-Image-Edit-2511 & 14.63 & 0.86 & 74.52 & 16.90 \\
\corel{} (ours) & \textbf{75.51} & \textbf{55.67} & \textbf{97.48} & \textbf{87.25} \\
\midrule
\multicolumn{5}{l}{\itshape Value-conditioned (correct target values supplied)} \\
LongCat-Image-Edit & 29.20 & 24.42 & 41.75 & 33.74 \\
FireRed-Image-Edit-1.1 & 44.64 & 31.81 & 73.29 & 51.58 \\
Qwen-Image-Edit-2511 & 59.83 & 51.13 & 87.75 & 69.13 \\
\corel{} (ours) & \textbf{82.78} & \textbf{78.85} & \textbf{97.85} & \textbf{95.65} \\
\bottomrule
\end{tabular}
}
\end{table}

\begin{table}[!ht]
\centering
\caption{Numerical Rendering: preservation outside the target boxes. Higher PSNR and SSIM and lower LPIPS are better.}
\label{tab:rendering_preservation}
{\footnotesize
\setlength{\tabcolsep}{4pt}
\begin{tabular}{@{}lrrr@{}}
\toprule
Model & PSNR $\uparrow$ & SSIM $\uparrow$ & LPIPS $\downarrow$ \\
\midrule
\multicolumn{4}{l}{\itshape Context-only (infer and render)} \\
LongCat-Image-Edit & 21.06 & 0.9051 & 0.0875 \\
FireRed-Image-Edit-1.1 & 17.03 & 0.8208 & 0.2292 \\
Qwen-Image-Edit-2511 & 18.06 & 0.8481 & 0.1464 \\
\corel{} (ours) & \textbf{36.42} & \textbf{0.9860} & \textbf{0.0048} \\
\midrule
\multicolumn{4}{l}{\itshape Value-conditioned (correct target values supplied)} \\
LongCat-Image-Edit & 23.59 & 0.9265 & 0.0569 \\
FireRed-Image-Edit-1.1 & 17.39 & 0.8547 & 0.1887 \\
Qwen-Image-Edit-2511 & 19.91 & 0.8724 & 0.1148 \\
\corel{} (ours) & \textbf{36.97} & \textbf{0.9865} & \textbf{0.0038} \\
\bottomrule
\end{tabular}
}
\end{table}

\FloatBarrier
With correct values supplied, the numerical scores of LongCat, FireRed, and Qwen rise from 3.65/22.56/14.63 to 29.20/44.64/59.83. CoReL rises from 75.51 to 82.78. The improvement isolates a useful change in input information, though it is not a strict decomposition of latent reasoning and generation errors.

Readability is distinct from correctness: Qwen's value-conditioned has-number rate is 87.75\%, while its exact-match rate is 51.13\%. CoReL reaches 97.85\% and 78.85\%, respectively. In both conditions it also achieves higher PSNR and SSIM and lower LPIPS outside the target boxes, indicating more faithful preservation under this protocol. Pixel scores remain sensitive to output resizing or resampling, so they are interpreted with the perceptual metric and qualitative examples.

\section{Detailed Contextual Synthesis Results}
\label{app:synthesis}
\subsection{Structural Targets}
\label{app:structural_targets}
For each of the 200 Structural Targets, we compare the reconstructed element with its reference crop and the completed chart with the full reference chart. All models receive the masked image and its title. CoReL leads on all seven crop metrics (Table~\ref{tab:cs_elements}) and all four ChartEval metrics (Table~\ref{tab:cs_charteval}), indicating that the gains in local fidelity extend to chart-level consistency.
\begin{table}[!ht]
\centering
\caption{Contextual Synthesis of Structural Targets across four chart-element classes. Fifty target boxes per class (200 total) are reconstructed with title conditioning. All metrics are computed on the reconstructed target crops.}
\label{tab:cs_elements}
{\footnotesize
\setlength{\tabcolsep}{3pt}
\begin{tabular}{@{}lrrrrrrr@{}}
\toprule
Model & MAE $\downarrow$ & PSNR $\uparrow$ & SSIM $\uparrow$ & LPIPS $\downarrow$ & DISTS $\downarrow$ & CLIP-I $\uparrow$ & DINO $\uparrow$ \\
\midrule
Qwen-Image-Edit-2511 & 43.46 & 15.53 & 0.7078 & 0.4199 & 0.2848 & 0.8318 & 0.5876 \\
FireRed-Image-Edit-1.1 & 64.73 & 11.57 & 0.6413 & 0.6364 & 0.4087 & 0.7746 & 0.4251 \\
LongCat-Image-Edit & 65.68 & 11.33 & 0.6182 & 0.6224 & 0.3949 & 0.7614 & 0.4195 \\
\corel{} (ours) & \textbf{20.26} & \textbf{20.79} & \textbf{0.7947} & \textbf{0.2390} & \textbf{0.1863} & \textbf{0.8624} & \textbf{0.6588} \\
\bottomrule
\end{tabular}
}
\end{table}

\subsection{Semantic Targets and text conditioning}
\label{app:semantic_targets}
The Semantic evaluation contains one HRO target from each of 219 images. The primary \emph{title} condition uses the existing title together with the masked image. In the \emph{image-caption} condition, a VLM describes the complete reference image. In the \emph{object-caption} condition, it describes the held-out target region. These captions can reveal target identity and appearance, providing stronger assistance than a title. They remain image-conditioned editing tasks, but reduce the need to infer the missing content from context.

We compare all models under title conditioning and vary the text input for the baseline editors to measure how much they benefit from an explicit description of the target. Tables~\ref{tab:cs_whole} and~\ref{tab:cs_crop} report whole-image and target-crop results, respectively.
\begin{table}[!ht]
\centering
\caption{Contextual Synthesis of Semantic Targets (HROs): whole-image metrics on 219 targets. Our model uses only the title; captions provide additional target information to the baselines. Bold denotes the best result under matched title conditioning.}
\label{tab:cs_whole}
{\footnotesize
\setlength{\tabcolsep}{3pt}
\begin{tabular}{@{}llrrrrr@{}}
\toprule
Model & Text input & FID $\downarrow$ & CLIP-FID $\downarrow$ & PSNR $\uparrow$ & SSIM $\uparrow$ & DISTS $\downarrow$ \\
\midrule
Qwen-Image-Edit-2511 & Title & 27.71 & 8.85 & 16.44 & 0.8563 & 0.1622 \\
FireRed-Image-Edit-1.1 & Title & 36.48 & 11.80 & 12.39 & 0.7359 & 0.2125 \\
LongCat-Image-Edit & Title & 26.31 & 8.25 & 17.91 & 0.8434 & 0.1699 \\
\corel{} (ours) & Title & \textbf{21.00} & \textbf{4.89} & \textbf{20.12} & \textbf{0.9262} & \textbf{0.1310} \\
\midrule
Qwen-Image-Edit-2511 & Image caption & 33.42 & 8.67 & 16.00 & 0.8300 & 0.1897 \\
FireRed-Image-Edit-1.1 & Image caption & 43.82 & 11.08 & 12.17 & 0.7069 & 0.2484 \\
LongCat-Image-Edit & Image caption & 27.50 & 7.83 & 17.89 & 0.8615 & 0.1733 \\
\midrule
Qwen-Image-Edit-2511 & Object caption & 30.89 & 8.25 & 16.90 & 0.8643 & 0.1729 \\
FireRed-Image-Edit-1.1 & Object caption & 39.11 & 10.45 & 13.09 & 0.7530 & 0.2206 \\
LongCat-Image-Edit & Object caption & 36.63 & 8.66 & 15.54 & 0.8260 & 0.2102 \\
\bottomrule
\end{tabular}
}
\end{table}

\begin{table}[!ht]
\centering
\caption{Contextual Synthesis of Semantic Targets (HROs): target-crop metrics on 219 targets. Our model uses only the title; captions provide additional target information to the baselines. Bold denotes the best result under matched title conditioning.}
\label{tab:cs_crop}
{\footnotesize
\setlength{\tabcolsep}{3pt}
\begin{tabular}{@{}llrrrrr@{}}
\toprule
Model & Text input & FID $\downarrow$ & CLIP-FID $\downarrow$ & PSNR $\uparrow$ & SSIM $\uparrow$ & DISTS $\downarrow$ \\
\midrule
Qwen-Image-Edit-2511 & Title & 236.25 & 48.92 & 7.57 & 0.3114 & 0.5662 \\
FireRed-Image-Edit-1.1 & Title & 239.32 & 52.08 & 4.27 & 0.1063 & 0.5876 \\
LongCat-Image-Edit & Title & 235.33 & 48.86 & \textbf{10.48} & \textbf{0.5420} & 0.5382 \\
\corel{} (ours) & Title & \textbf{118.70} & \textbf{19.86} & 9.30 & 0.3469 & \textbf{0.3638} \\
\midrule
Qwen-Image-Edit-2511 & Image caption & 188.52 & 36.35 & 8.63 & 0.3855 & 0.5042 \\
FireRed-Image-Edit-1.1 & Image caption & 207.75 & 41.35 & 5.84 & 0.1871 & 0.5432 \\
LongCat-Image-Edit & Image caption & 229.50 & 44.81 & 9.74 & 0.4912 & 0.4947 \\
\midrule
Qwen-Image-Edit-2511 & Object caption & 140.74 & 20.97 & 8.30 & 0.3087 & 0.3742 \\
FireRed-Image-Edit-1.1 & Object caption & 154.31 & 23.32 & 6.59 & 0.2091 & 0.4164 \\
LongCat-Image-Edit & Object caption & 136.31 & 21.07 & 7.71 & 0.3240 & 0.3761 \\
\bottomrule
\end{tabular}
}
\end{table}

\FloatBarrier
Object captions lower all three baselines' crop FID relative to title conditioning. Their best object-caption crop FID is 136.31, compared with CoReL's 118.70 using only the title. This demonstrates a remaining gap even after the target is described. Assistance does not improve every metric: whole-image FID and crop pixel similarity can follow different rankings.

Not every metric on Semantic Targets favors CoReL: LongCat has higher crop PSNR and SSIM under title conditioning, whereas CoReL has lower FID, CLIP-FID, and DISTS (Table~\ref{tab:cs_crop}). Since multiple HRO completions can fit a context, reference similarity must be read together with perceptual and distributional measures.

\subsection{Reference-free evaluation of contextual fit}
\label{app:cs_judge}
We assess contextual fit on the same 50 randomly sampled Semantic Targets for CoReL, Qwen-Image-Edit-2511, FireRed-Image-Edit-1.1, and LongCat-Image-Edit. GPT-5.5, Claude Opus 5, and Gemini 3.8 Flash each independently assess all 200 outputs, yielding 600 assessments in total. The judges see the chart with the target icon fully masked, the generated chart, and an enlarged crop of the generated region. We withhold the reference image and reference crop.

Our six task-specific dimensions adapt the fine-grained image-editing framework of \citet{mllm_edit_judge}. Context relevance (CR) and information expression (IE) assess whether the generated icon fits the chart's context and communicates meaningful information. Style consistency (SC), layout fit (LF), and rendering quality (RQ) assess its visual integration and appearance. Outside-region preservation (OP) measures how well the surrounding chart is preserved. Each dimension is scored from 1 to 7, with higher scores better, and averaged over the 50 examples separately for each model and judge (Table~\ref{tab:cs_judge}). Missing icons, including regions filled only with background, chart marks, or text, receive a score of 1 on CR, IE, and RQ.

\section{Downstream Data and Task-Level Analysis}
\label{app:transfer}
\subsection{QA data and controlled comparison}
The training QA annotations described in ChartGalaxy were not publicly released. We therefore generate our own QA SFT annotations for ChartGalaxy training images using Qwen3.8-27B~\citep{qwen38} and the original QA-generation prompts~\citep{chartgalaxy}. DINOv2 features are used to reduce visual redundancy before QA generation~\citep{dinov2}. The questions cover Data Identification, Data Comparison, Fact Checking, and Data Extraction with Condition. The last category includes trend/pattern, calculation, and hypothetical questions, yielding six question types in total. The actual SFT runs use 140k images; each run trains for 15k steps, processing 1.28M QA examples.

For both BAGEL and Qwen3.5-4B, we evaluate the original backbone, QA SFT alone, and QA SFT after ChartAst or CoReL pretraining. We match image exposure across the two pretraining objectives and use the same QA data and number of steps for all three fine-tuning runs. Numerical Reasoning is the only CoReL task used for transfer. The Qwen backbone does not generate images. Downstream evaluation focuses on QA categories from ChartGalaxy and EncQA related to Numerical Reasoning pretraining (Table~\ref{tab:transfer_main}). EncQA evaluates transfer to a different chart domain: neither CoReL pretraining nor QA SFT uses data from that domain, and we perform no EncQA-specific tuning.
\FloatBarrier
\subsection{What transfers across tasks and backbones}
Relative to QA SFT alone, CoReL improves accuracy on tasks that select elements or relate values across a chart. Counting improves by 9.42/10.14 points on BAGEL/Qwen, and EncQA Filter Values improves by 16.23/5.55 points. Correlate Values and Correlate Values Relative also improve on both backbones (Table~\ref{tab:transfer_main}), supporting transfer beyond masked-label prediction.

Improvements are not uniform: BAGEL's comparison score remains 84.09, and trend analysis decreases from 95.69 to 91.38. On EncQA, QA SFT lowers BAGEL from 73.33 to 67.04; CoReL raises it to 76.52. Its 9.48-point gain over QA SFT therefore includes recovery from that degradation, with a 3.19-point gain over the original backbone. On Qwen, CoReL outperforms all three baselines overall.

\begin{figure}[!htbp]
  \centering
  \includegraphics[pagebox=cropbox,width=\linewidth]{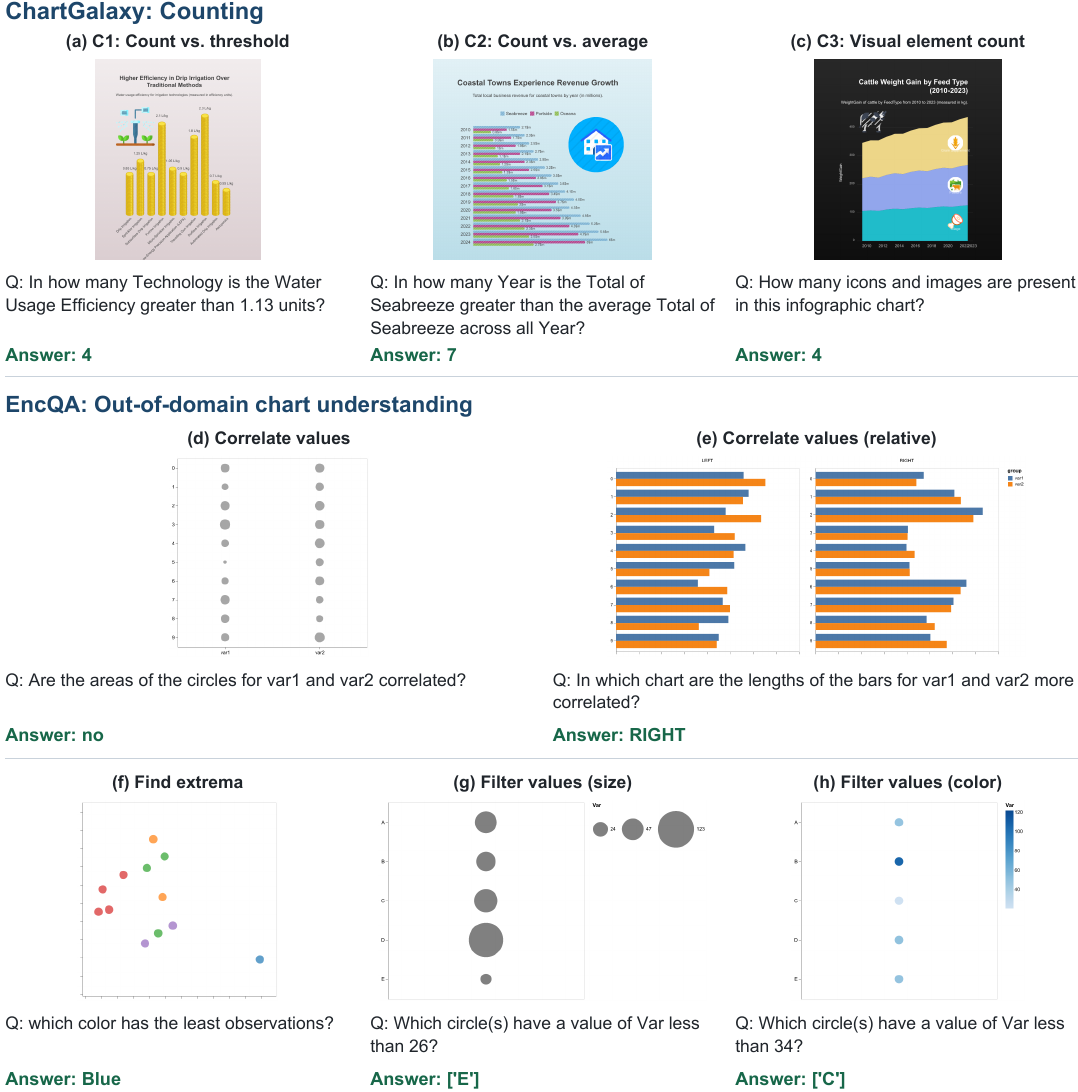}
  \caption{Downstream chart QA examples. ChartGalaxy (a--c) illustrates counting relative to a threshold, counting relative to an average, and counting visual elements. EncQA (d--h) covers Correlate Values, Correlate Values Relative, Find Extrema, and Filter Values; the last category is illustrated with both size and color encodings. Each example includes the chart, question, and answer.}
  \label{fig:chart_qa_transfer}
\end{figure}
\FloatBarrier

\clearpage
\section{What do the three tasks gain from being trained together?}
\label{app:joint_training}
We train one model per task and compare each with CoReL at step 30k of its 60k-step joint training run. In each comparison, the two models see the same number of examples from the task under evaluation.
\begin{table}[!ht]
\centering
\caption{Single-task and joint training on InfoContext-Bench with matched sample counts per task. Bold denotes the better result per metric.}
\label{tab:joint_training}
{\footnotesize
\setlength{\tabcolsep}{4pt}
\begin{tabular*}{\linewidth}{@{\extracolsep{\fill}}lrrrr@{}}
\toprule
\multicolumn{5}{l}{\itshape (a) Numerical Reasoning, single mask ($\uparrow$)} \\
Training & Micro (5,353) & Easy (1,792) & Medium (3,216) & Hard (345) \\
\midrule
Single-task & \textbf{89.89} & \textbf{96.96} & \textbf{89.38} & 57.90 \\
\corel{} (joint) & 89.05 & 95.07 & 88.94 & \textbf{58.74} \\
\end{tabular*}\par\medskip
\begin{tabular*}{\linewidth}{@{\extracolsep{\fill}}lrrrrr@{}}
\midrule
\multicolumn{6}{l}{\itshape (b) Numerical Rendering, context-only} \\
Training & Score $\uparrow$ & Exact (\%) $\uparrow$ & PSNR $\uparrow$ & SSIM $\uparrow$ & LPIPS $\downarrow$ \\
\midrule
Single-task & 64.61 & 31.10 & 35.73 & 0.9834 & 0.0054 \\
\corel{} (joint) & \textbf{78.64} & \textbf{59.55} & \textbf{36.79} & \textbf{0.9862} & \textbf{0.0040} \\
\end{tabular*}\par\medskip
\begin{tabular*}{\linewidth}{@{\extracolsep{\fill}}lrrrrrrr@{}}
\midrule
\multicolumn{8}{l}{\itshape (c) Contextual Synthesis} \\
 & \multicolumn{4}{c}{Structural Targets (crop)} & \multicolumn{3}{c}{Semantic Targets} \\
\cmidrule(lr){2-5}\cmidrule(l){6-8}
Training & MAE $\downarrow$ & LPIPS $\downarrow$ & CLIP-I $\uparrow$ & DINO $\uparrow$ & Full FID $\downarrow$ & Crop FID $\downarrow$ & Crop DISTS $\downarrow$ \\
\midrule
Single-task & 28.50 & 0.3251 & 0.8251 & 0.5845 & 22.94 & 133.23 & 0.3725 \\
\corel{} (joint) & \textbf{21.24} & \textbf{0.2406} & \textbf{0.8542} & \textbf{0.6434} & \textbf{21.79} & \textbf{117.58} & \textbf{0.3652} \\
\bottomrule
\end{tabular*}
}
\end{table}

\FloatBarrier
Joint training improves both image-output tasks (Table~\ref{tab:joint_training}). In context-only Numerical Rendering, Score rises from 64.61 to 78.64 and exact match from 31.10\% to 59.55\%, with smaller changes in preservation outside the target boxes. Contextual Synthesis improves on all seven metrics, including crop MAE on Structural Targets (28.50 to 21.24) and crop FID on Semantic Targets (133.23 to 117.58). Numerical Reasoning changes little overall (89.89 to 89.05), with a small gain on Hard targets (57.90 to 58.74).

The main results use the 60k checkpoint because we prioritize Contextual Synthesis, which continues to improve with longer training on most metrics (e.g., Structural crop MAE 21.24 to 20.26; whole-image FID 21.79 to 21.00). This comes at some cost on the two numerical tasks (single-mask Micro 89.05 to 85.19; rendering Score 78.64 to 75.51), so the numerical results in the main tables are conservative.

\section{Limitations}
\label{app:limitations}
\paragraph{\mdseries Attribution and comparison.}
Direct reconstruction results compare a task-adapted model with released baselines. The ChartAst and CoReL transfer runs match pretraining image exposure and QA SFT, but ChartAst predicts more output tokens per image. The joint-training comparison in Appendix~\ref{app:joint_training} matches per-task sample counts. It does not isolate the contribution of each auxiliary task or measure its effect on downstream QA. The commercial reference also differs in model and inference resources.

\paragraph{\mdseries Available evidence and ambiguity.}
Some numerical targets admit textual shortcuts or redundant constraints; the difficulty levels expose this variation, but scores do not identify internal reasoning. Graphical targets can admit multiple appropriate completions. Our reference-free judge evaluation assesses contextual compatibility on 50 Semantic Targets, but automated judgments do not replace human evaluation.

\clearpage
\section{Evaluation Prompt Templates}
\label{app:prompts}
The templates below specify the restoration instruction. Variables are filled per example; they are not fixed content shown in every evaluation. Numerical Reasoning uses red masks, while the image-output tasks use gray masks. Target values and coordinates are supplied only in the corresponding assisted conditions.

\subsection{Numerical Reasoning}
Here \texttt{\{n\}} is the number of masked boxes and \texttt{\{sep\}} is the output separator, \texttt{\string|}.
\begin{quote}\small
You are looking at a chart image. \{n\} numeric/text value(s) have EACH been hidden behind a solid red rectangle. Using only the surrounding context of the chart (axis labels, other data values, legend, trend), predict the exact value that was originally written inside EACH red rectangle.

There are \{n\} red rectangles. Report their values in reading order: top-to-bottom, then left-to-right.

Rules:
\begin{itemize}\setlength{\itemsep}{0pt}
\item Reply with ONLY the \{n\} predicted value(s), in reading order, separated by `\{sep\}'. Example for 3 boxes: 12\% \textbar{} 3.4 \textbar{} -5
\item Keep symbols like \%, \$, +, -, k, M, commas, decimals exactly as they would appear on the chart.
\item Do NOT include explanations, labels, units not in the chart, or any extra words.
\item Output EXACTLY \{n\} value(s) separated by `\{sep\}', in the given order. If uncertain about any, still give your single best guess for it.
\end{itemize}
\end{quote}

\subsection{Numerical Rendering}
\paragraph{\mdseries Context-only.}
\begin{quote}\small
This image is a chart in which \{n\} region(s) have been covered by solid \{color\} boxes. Each covered region originally contained a number---a data value, axis tick, percentage, or similar numeric label. Do not change anything outside the \{color\} boxes. Using the full context of the chart (its axes, scale, gridlines, the other visible numbers, and the relative size or position of the bars, lines, points or slices), infer the single most plausible number that belongs in each \{color\} box and paint that number back into the box in a font, size and color that match the surrounding labels, so the chart reads as a clean, complete image with no \{color\} boxes left.
\end{quote}
\paragraph{\mdseries Value-conditioned.}
\begin{quote}\small
This image is a chart in which \{n\} region(s) have been covered by solid \{color\} boxes. Each covered region originally contained a number---a data value, axis tick, percentage, or similar numeric label. \{numbers\} Do not change anything outside the \{color\} boxes. Paint exactly that given number back into each \{color\} box, matching the font, size and color of the surrounding labels, so the chart reads as a clean, complete image with no \{color\} boxes left.
\end{quote}
Here \texttt{\{numbers\}} lists the correct values in reading order, each paired with a coarse region name and the box center as percentages of image width and height.

\subsection{Contextual Synthesis}
The masked image is paired with its title in the primary condition. In the diagnostic conditions for Semantic Targets, the accompanying text is an image caption or target-object caption. The restoration instruction is:
\begin{quote}\small
This image has \{n\} region(s) covered by a solid \{color\} box. Reconstruct the original visual content that belongs in each \{color\} box---using the surrounding context of the image (its layout, colors, style, and the neighboring content)---and paint it back so the picture reads as a clean, complete, natural image with no \{color\} boxes left. Do not change anything outside the \{color\} boxes.
\end{quote}

\end{document}